\documentclass[10pt,twocolumn,letterpaper]{article}

\usepackage[pagenumbers]{cvpr} 

\usepackage{multirow}
\usepackage{colortbl}

\definecolor{cvprblue}{rgb}{0.21,0.49,0.74}
\usepackage[pagebackref,breaklinks,colorlinks,allcolors=cvprblue]{hyperref}

\def\confName{CVPR}
\def\confYear{2027}

\title{DuoFrame: Steering Vision-Language-Action Models Towards Robust Spatial Grounding}

\author{%
  Yanyan Zhang\quad
  Xinpeng Li\quad
  Wang Yang\quad
  Chaoda Song\quad
  Shouren Wang\\
  Mohsen Hariri\quad
  Debargha Ganguly\quad
  Kai Ye\quad
  Vipin Chaudhary\thanks{Co-corresponding authors}\quad
  Yu Yin\footnotemark[1]\\[4pt]
  Case Western Reserve University\\
  {\small\href{mailto:yxz3106@case.edu}{\texttt{yxz3106@case.edu}}}
}

\begin{document}
\maketitle
\begin{abstract}

Vision-Language-Action (VLA) models offer flexible robotic manipulation, yet struggle with altered or missing spatial cues including viewpoint shifts and occlusions. Existing approaches based on visual augmentation or 3D-aware representation learning require policy adaptation, whereas observation reconstruction depends on reliable image synthesis. Our key insight is that object-level spatial relationships can provide an independent basis for motion steering, complementing the visuomotor capabilities of VLAs. We therefore propose DuoFrame, a dual-branch method that pairs an independent controller grounded in the robot coordinate frame with a frozen VLA that uses the original image frames for manipulation. The Steering Branch predicts the general direction of end-effector motion from task-relevant object states in a shared robot coordinate frame, while the Manipulation Branch retains the VLA’s original visual inputs and provides fine-grained pose adjustments. Both branches jointly control the robot through action-level fusion, enabling robust spatial grounding under visual shifts while leaving the VLA unchanged and avoiding visual reconstruction errors. Across multiple simulation benchmarks and VLA backbones, DuoFrame improves success rates by up to 42.24 percentage points over the base policies and outperforms the strongest competing method by up to 25.30 points. These gains carry over to the real robot, where DuoFrame improves the average success rate by 44.44 percentage points over the base policy.

\end{abstract}    
\section{Introduction}
\label{sec:intro}

\begin{figure}[t]
    \centering
    \includegraphics[width=0.85\linewidth]{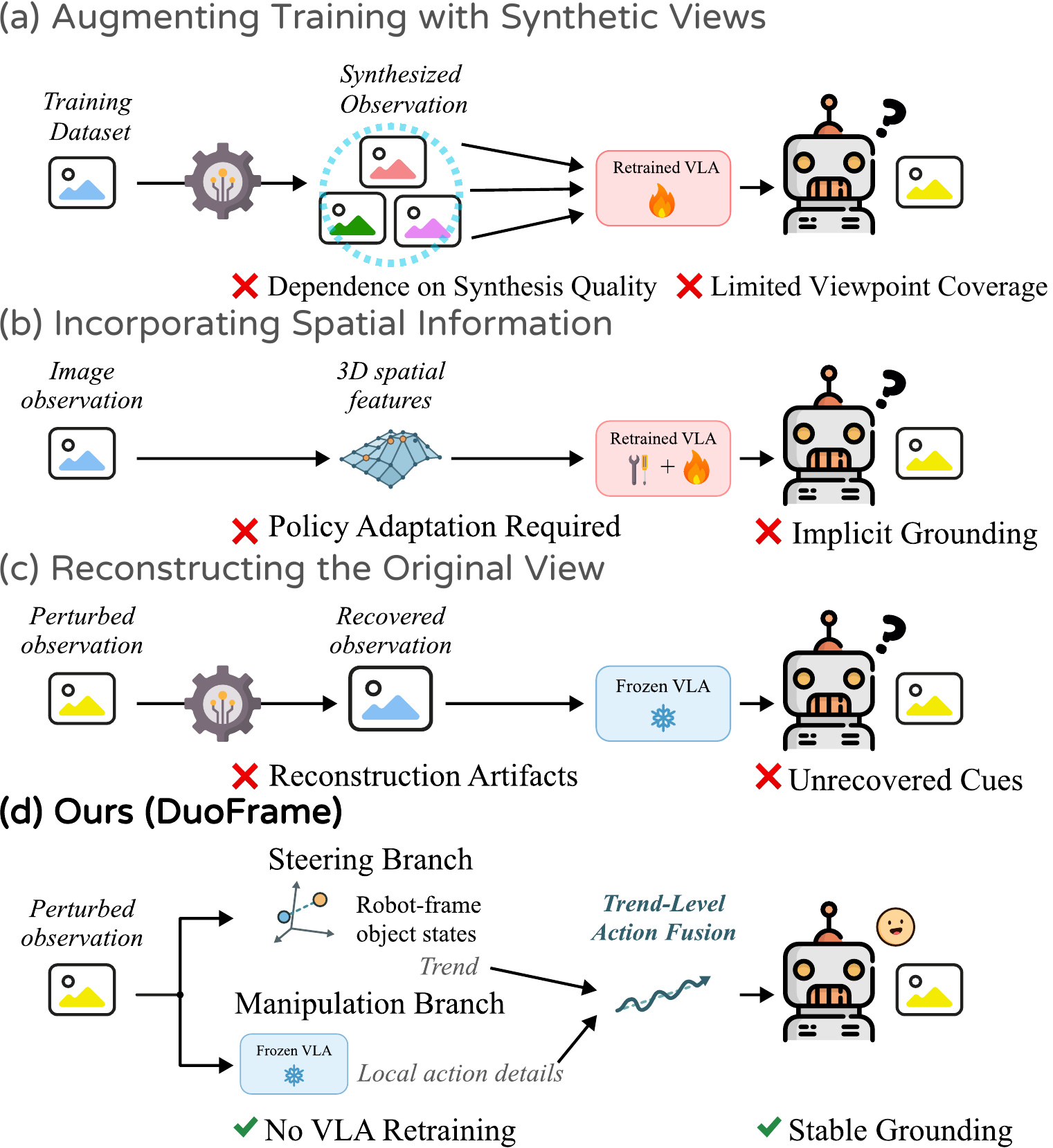}
    \caption{\textbf{Handling spatial shifts in VLAs.} (a) View augmentation depends on synthesis quality and viewpoint coverage. (b) Spatial encodings require policy adaptation and leave grounding implicit. (c) Reconstruction can distort geometry or omit occluded objects. (d) DuoFrame maintains object states in the robot base frame to steer VLAs when spatial cues are missing or altered.}
    \label{fig:teaser}
\end{figure}

Built on vision-language model (VLM) backbones, Vision-Language-Action (VLA) models directly map visual observations and language instructions to robot actions, improving generalization and flexibility over conventional approaches, including in environments with novel layouts and objects~\citep{RT2,pi0,pi05,li2024vision,diffusionvla}. However, this generalization does not extend reliably to large-scale changes in observed spatial relationships or substantial loss of spatial information, such as those caused by large viewpoint rotations or extensive occlusions~\citep{zhang2026grounding,liu2026activevla}. The limitations of VLA models in spatial grounding stem from the characteristics of robot demonstration data, their training paradigm and short observation horizon, and the representations inherited from VLM backbones~\citep{saxena2025matters,ye2026spatially,chen2024spatialvlm}. First of all, the high cost of robot data collection restricts viewpoint diversity in training demonstrations~\citep{pan2026one,YangS-RSS-25}. Coupled with end-to-end training, this limited diversity can encourage VLA models to rely on global scene configurations, making them sensitive to substantial changes in viewpoint or spatial arrangement~\citep{LIBEROPlus,tang2026movingeye}. Moreover, to reduce inference latency, large VLA models often predict actions from single-frame observations without access to temporal history~\citep{OpenVLA,lin2026hif}. This lack of temporal context limits their ability to recover spatial information obscured by occlusions or unavailable in the current view~\citep{RoboMME,SOMA}. Finally, the semantic representations learned by VLM backbones do not necessarily preserve the precise spatial relationships required for manipulation~\citep{kamathwhats,chen2024spatialvlm}. Although these representations support object recognition and semantic understanding from 2D images, they may be insufficient to infer the geometry needed for accurate action prediction~\citep{pmlr-v305-li25g,FALCON}. This mismatch between the semantic objectives of VLM pretraining and the spatial demands of robotic control limits the transfer of VLM capabilities to VLA models~\citep{feng2026spatial,li2026bridgevla}. In practice, real-world visual observations rarely match the conditions represented in the training data exactly, or remain free of occlusions and other visual disturbances, making this limitation a major obstacle to the general applicability of VLA models~\citep{rasouli2026distracted,guo2026robustness}.

\begin{figure}[!t]
    \centering
    \includegraphics[width=0.9\linewidth]{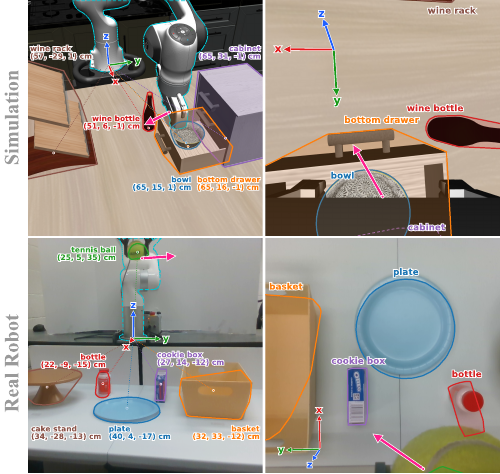}
   \caption{\textbf{Steering Branch in simulation and on the real robot.}
    The dashed \textcolor[HTML]{008A9B}{cyan} outline \textit{(left)} shows the robot arm model projected into the image using the estimated camera pose.
    \textcolor[HTML]{CF2929}{R}\textcolor[HTML]{27832F}{G}\textcolor[HTML]{315FD4}{B} axes mark the robot base frame, \textcolor[HTML]{B85A00}{col}\textcolor[HTML]{1879B5}{or}\textcolor[HTML]{8951B4}{ed} contours show estimated object poses, and \textcolor[HTML]{DE187D}{pink} arrows indicate the predicted translation trend.}
    \label{fig:steering_vis}
\end{figure}

\begin{figure*}[!t]
    \centering
    \includegraphics[width=0.9\textwidth]{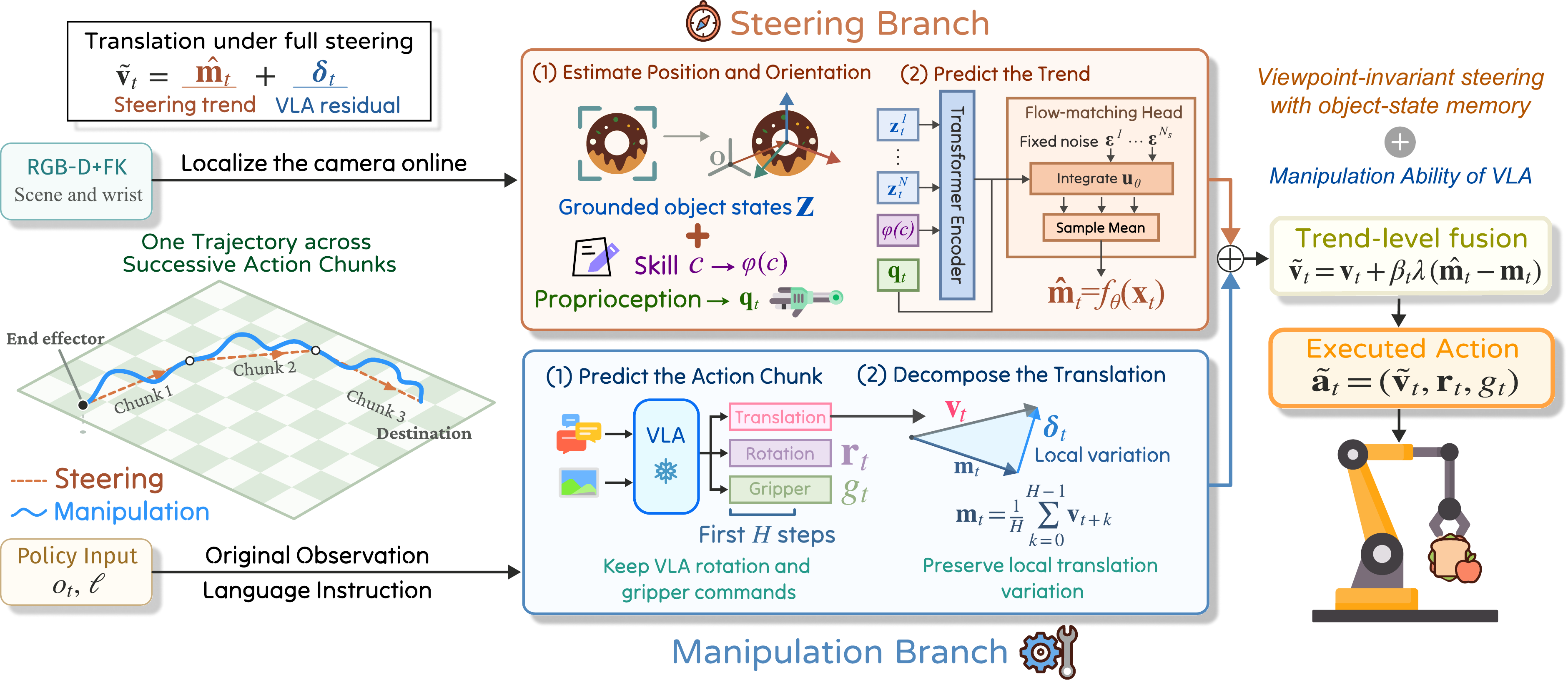}
    \caption{\textbf{Overview of DuoFrame.} The \textcolor[HTML]{C97950}{\textit{Steering Branch}} maintains object states in the robot base frame across viewpoint shifts and occlusions and predicts the translation trend from object--robot spatial relationships. The \textcolor[HTML]{5188BD}{\textit{Manipulation Branch}} decomposes translation in the frozen VLA's action chunk into its mean over the first $H$ steps and the local variation. \textit{Trend-Level Action Fusion} corrects the VLA's translation trend while preserving its local variation, end-effector orientation, and gripper commands.}
    \label{fig:pipeline}
\end{figure*}

Existing approaches to addressing this limitation can be broadly classified into three strands (Fig.~\ref{fig:teaser}). The first expands training diversity by synthesizing observations from additional viewpoints to cover changes in spatial relationships~\citep{VISTA,InfiNoVA}. These methods require policy training on augmented data, with robustness depending on the coverage and quality of the generated views~\citep{VISTA}. The second incorporates spatial information through 3D encodings, geometric features, or representation alignment~\citep{SpatialVLA,GeoAwareVLA,SpatialForcing}. Even after adaptation, the policy must still infer the target’s position in the robot frame from altered or incomplete visual cues. The third keeps the policy frozen and reconstructs or edits its observations to reduce visual distribution shifts~\citep{AnyCamVLA,BYOVLA}. However, reconstruction errors can distort task-relevant spatial details, particularly under large viewpoint changes or extensive occlusions. Other methods explore visual feature filtering, representation regularization, and camera-aware action parameterization to improve robustness~\citep{StableVLA,AnchorAlign,CamVLA}. All those approaches improve the information available to the VLA or develop its implicit 3D understanding to handle changes in 2D observations. Yet they leave a stable basis for spatial grounding underexplored: object–robot spatial relationships remain unchanged by viewpoint shifts or occlusions and can support control independently of the VLA’s visual interpretation.

We therefore propose \textbf{DuoFrame}, a dual-branch method that grounds the actions of a frozen VLA in object--robot spatial relationships, reducing reliance on visual interpretation alone. The \emph{Steering Branch} estimates object states in the robot coordinate frame by estimating the camera pose online from the robot's geometry and maintaining object states over time. A lightweight model then uses these states to predict the translation trend of the upcoming motion (Fig.~\ref{fig:steering_vis}). In this way, the model receives a consistent spatial representation maintained over time, even when spatial cues in 2D observations change or become unavailable. The \emph{Manipulation Branch} consists of the frozen VLA, retaining its original observations and visuomotor capabilities. Action-level fusion replaces only the VLA's translation trend with the Steering Branch's prediction, retaining its local variations, end-effector orientation, and gripper commands. Motion is thus grounded in spatial relationships unaffected by viewpoint shifts or occlusions, while detailed object interactions are handled by the VLA using its original visual observations, without policy retraining or observation reconstruction. Our contributions can be summarized as follows:

\begin{itemize}
    \item We propose DuoFrame, a dual-branch method that steers frozen VLAs using object--robot spatial relationships in the robot coordinate frame, combining accurate spatial grounding with the VLA's manipulation flexibility.
    \item We show that VLA policies retain useful visuomotor capabilities under spatial shifts, and that object--robot spatial relationships can compensate for spatial grounding errors caused by viewpoint shifts and occlusions.
    \item Extensive experiments across multiple VLA backbones and benchmarks demonstrate consistent success-rate gains of up to 42.24 percentage points in simulation, with DuoFrame outperforming the strongest competing method by up to 25.30 points. In the real-robot experiment, DuoFrame achieves an average gain of 44.44 percentage points over the base policy.
\end{itemize}

\section{Related Work}

\subsection{Vision-Language-Action Models}

Vision-Language-Action (VLA) models extend pretrained VLMs with action generation, either by decoding discretized action tokens~\citep{RT2,OpenVLA} or through continuous action heads based on flow matching, diffusion, or parallel regression that predict multi-step action chunks~\citep{pi0,pi05,gr00t,OpenVLAOFT}. To tighten the coupling between perception and action, several models condition on or reason over intermediate spatial representations, such as trajectory sketches~\citep{RTTrajectory}, visual traces~\citep{TraceVLA}, 2D paths~\citep{HAMSTER}, or depth tokens~\citep{MolmoAct}. These representations, however, are defined in the image space of the current camera and therefore inherit its viewpoint~\citep{HAMSTER}. Systematic evaluations identify the camera viewpoint as one of the factors to which visuomotor policies and VLAs generalize worst~\citep{Xie2023Decomposing,LIBEROPlus}. Since VLAs output end-effector motion in the robot base frame, DuoFrame treats the VLA as a frozen module and operates only on the translation of its action chunk, in the same frame used to estimate object states.

\subsection{Spatial Awareness and Robustness of Vision-Language-Action (VLA) Models}

Beyond the strategies discussed in Sec.~\ref{sec:intro}, recent works make the policy aware of camera or robot-centric geometry~\citep{CamCond,Adapt3R,SeeRVLA,FourDVLA,FALCON,GeoAlign} or adapt its visual pathway to new viewpoints~\citep{VLAGeneralizable}, while memory-augmented VLAs handle occlusion by retaining past observations as latent or spatial memories~\citep{MemoryVLA,HAMLET,SlotSSM,SOMA}. These methods train or adapt the policy to use the added information~\citep{HAMLET}, and many require calibrated cameras~\citep{Adapt3R} or target-view data~\citep{VLAGeneralizable}. Other works ground manipulation in explicit object states, either replacing the learned policy with object-centric policies or constraint planners~\citep{ObjCentric3D,SPOT,ReKep,OmniManip}, or guiding frozen VLAs through affordance-based interventions, energy or reward guidance on action sampling, and object-pose residual policies~\citep{AFI,OmniGuide,VLS,ObjResRL}. Their spatial cues, however, assume a fixed camera calibration~\citep{AFI,OmniGuide} or continuously visible objects~\citep{ObjResRL}, the very conditions broken by viewpoint shifts and occlusions, and encode the task as hand-designed or VLM-generated objectives~\citep{OmniGuide,VLS,ObjResRL}. DuoFrame instead localizes the camera online and maintains object states through occlusion. Its Steering Branch uses object--robot spatial relationships to correct the VLA's translation trend.

\section{Methodology}
\label{sec:method}

DuoFrame grounds a frozen VLA's translation trend in object states maintained in the robot base frame (Fig.~\ref{fig:pipeline}). In this setting (Sec.~\ref{sec:formulation}), the Steering Branch predicts a trend from object--robot spatial relationships (Sec.~\ref{sec:steering}), while the Manipulation Branch extracts local translation variation from the VLA's action chunk and supplies its rotation and gripper commands (Sec.~\ref{sec:manipulation}). Trend-level action fusion combines both outputs at execution (Sec.~\ref{sec:fusion}).

\subsection{Problem Formulation}
\label{sec:formulation}
At control step $t$, a VLA policy $\pi$ receives an observation $o_t$, comprising camera images and robot proprioception, and a language instruction $\ell$, and predicts a $K$-step action chunk
\begin{equation}
\mathbf{A}_t = \pi(o_t, \ell) = (\mathbf{a}_t, \dots, \mathbf{a}_{t+K-1}),
\label{eq:vla}
\end{equation}
where each action $\mathbf{a}_j = (\mathbf{v}_j, \mathbf{r}_j, g_j)$ consists of the end-effector translation $\mathbf{v}_j \in \mathbb{R}^3$ and rotation $\mathbf{r}_j \in \mathbb{R}^3$, both expressed in the robot base frame $\{B\}$, and the gripper command $g_j$. The robot executes the first $H$ actions of each chunk before querying the VLA again. We call the mean translation over these $H$ steps the \emph{translation trend}. A viewpoint shift can change the apparent direction from the end effector to an object, and an occlusion can hide the object altogether. Our goal is to correct the trend under these spatial shifts while retaining the VLA's step-to-step adjustments.

\subsection{Steering Branch}
\label{sec:steering}
The Steering Branch predicts $\hat{\mathbf{m}}_t$ from a representation that stays consistent when the image changes: object states in $\{B\}$, maintained over time.

\noindent\textbf{Object states in the robot frame.} A perception module estimates the state $\mathbf{s}^i_t = (\mathbf{p}^i_t, \mathbf{R}^i_t, \kappa^i_t)$ of each scene entity $i \in \{1, \dots, N\}$, \ie, an object, a fixture, or an articulated part, namely its position, orientation, and openness in $\{B\}$, from RGB-D images of the third-person and wrist cameras. The third-person camera is localized online by registering the robot's own model, posed by forward kinematics, to its observed depth, so this camera needs no extrinsic calibration and is re-localized when it moves. Objects are segmented, identified, and registered with SAM~3~\citep{SAM3}, DINOv2~\citep{DINOv2}, and FoundationPose~\citep{FoundationPose}. Between updates and under occlusion, each state keeps its last estimate, and a grasped object moves with the hand by forward kinematics.

\noindent\textbf{Task grounding.} A matching module maps the instruction to a skill description $c$ and assigns each entity a role $\rho^i$, such as target, destination, or other. Each entity is named by its category $n^i$; an entity of an unseen category takes the training category with the most similar 3D shape, so the Steering Branch receives only training categories.

\noindent\textbf{Trend prediction.} A lightweight model $f_\theta$ predicts the trend from these states. Each entity is encoded as a token
\begin{equation}
\begin{aligned}
\mathbf{z}^i_t = \big[\,&\phi(\rho^i, n^i),\ \Delta\mathbf{p}^i_t,\ \|\Delta\mathbf{p}^i_t\|,\\
&\Delta\mathbf{p}^i_t / \|\Delta\mathbf{p}^i_t\|,\ \psi(\mathbf{R}^i_t),\ \kappa^i_t\,\big],
\end{aligned}
\label{eq:token}
\end{equation}
where $\phi$ is a frozen sentence encoder~\citep{MiniLM} applied to the role and category name, $\Delta\mathbf{p}^i_t = \mathbf{p}^i_t - \mathbf{p}^{\mathrm{ee}}_t$ is the position relative to the end effector, and $\psi$ encodes the orientation together with the entity's extents and rotational symmetry. A Transformer encoder processes the entity tokens with the encoded skill description $\phi(c)$ as a class token; its output, together with the robot state $\mathbf{q}_t$ (recent gripper openings and the current end-effector orientation), conditions a flow-matching head~\citep{FlowMatching,RectifiedFlow} that outputs $\hat{\mathbf{m}}_t = f_\theta(\mathbf{x}_t)$, with $\mathbf{x}_t = (c, \{\mathbf{z}^i_t\}_{i=1}^{N}, \mathbf{q}_t)$. The prediction is conditioned on the skill description, entity tokens, and robot state, and requires neither images nor VLA outputs.

$f_\theta$ is trained on demonstrations, with the demonstrated translation trend as the target:
\begin{equation}
\mathbf{y}_t = \frac{1}{H}\sum_{k=0}^{H-1}\mathbf{v}^{*}_{t+k},
\label{eq:label}
\end{equation}
\begin{equation}
\mathcal{L}(\theta) = \mathbb{E}_{\tau, \boldsymbol{\epsilon}}\big\|\mathbf{u}_\theta(\mathbf{y}^{\tau}_t, \tau \mid \mathbf{x}_t) - (\mathbf{y}_t - \boldsymbol{\epsilon})\big\|^2,
\label{eq:loss}
\end{equation}
where $\mathbf{v}^{*}$ denotes the demonstrated translation commands, $\mathbf{u}_\theta$ is the velocity field of the head, $\mathbf{y}^{\tau}_t = (1-\tau)\boldsymbol{\epsilon} + \tau\mathbf{y}_t$, $\boldsymbol{\epsilon} \sim \mathcal{N}(\mathbf{0}, \mathbf{I})$, and $\tau \sim \mathcal{U}[0,1]$. The inputs $\mathbf{x}_t$ are obtained by running the same perception and matching on the demonstrations, so training and deployment use the same state-estimation pipeline. Objects assigned the \emph{other} role are randomly marked as missing during training, with their geometric features zeroed and a missing-state flag set, matching the input such objects receive when they are not estimated at test time. At inference, $\hat{\mathbf{m}}_t$ is the mean of $N_s$ samples integrated from fixed noise.

\begin{figure*}[!t]
    \centering
    \includegraphics[width=0.9\textwidth]{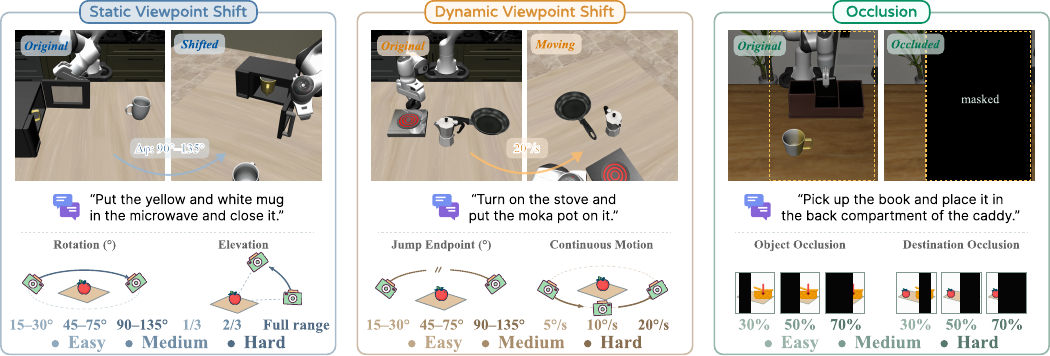}
    \caption{\textbf{Spatial perturbations on LIBERO-Long.} The top row pairs original and perturbed views for \textcolor[HTML]{4E7EA9}{\textit{static viewpoint shifts}}, \textcolor[HTML]{D88F34}{\textit{dynamic viewpoint shifts}}, and \textcolor[HTML]{069064}{\textit{occlusion}}. The schematics below illustrate the six perturbation families and their difficulty levels.}
    \label{fig:bench}
\end{figure*}

\begin{figure}[!t]
    \centering
    \includegraphics[width=0.9\linewidth]{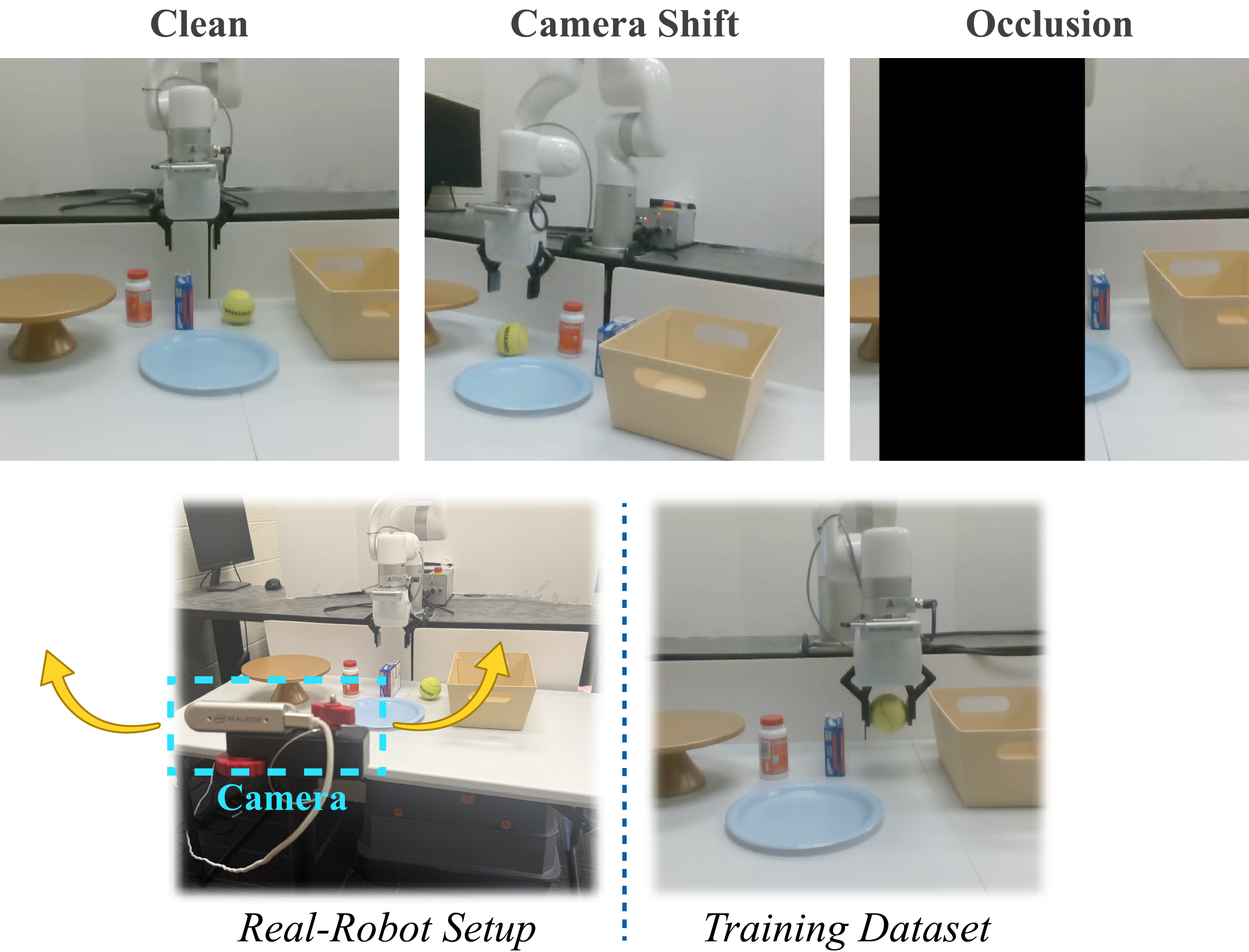}
    \caption{\textbf{Real-robot setup on the xArm6.} The top row shows the clean, camera shift, and occlusion conditions. The bottom row shows the setup \textit{(left)} and a \textit{Training Dataset} frame \textit{(right)}.}
    \label{fig:real_setup}
\end{figure}

\subsection{Manipulation Branch}
\label{sec:manipulation}
The Manipulation Branch runs the frozen policy $\pi$ on its original observation $o_t$ and instruction $\ell$. DuoFrame reads the resulting action chunk $\mathbf{A}_t$ (Eq.~\eqref{eq:vla}) through the policy's action interface, so the branch requires no access to the VLA's internal features or sampling process.

Over the $H$-step execution window, we compute the VLA's translation trend $\mathbf{m}_t$ and the \emph{local variation} $\boldsymbol{\delta}_t$ of the current step:
\begin{equation}
\mathbf{m}_t = \frac{1}{H}\sum_{k=0}^{H-1} \mathbf{v}_{t+k}, \qquad \boldsymbol{\delta}_t = \mathbf{v}_t - \mathbf{m}_t.
\label{eq:trend}
\end{equation}
For each executed step, the branch supplies its translation and the chunk mean to fusion. This lets DuoFrame correct the trend while retaining local variation. The end-effector rotation and gripper command pass directly to execution.

\subsection{Trend-Level Action Fusion}
\label{sec:fusion}
The two branches are fused in the action space. The executed action $\tilde{\mathbf{a}}_t = (\tilde{\mathbf{v}}_t, \mathbf{r}_t, g_t)$ keeps the rotation and gripper commands of the VLA and replaces its translation trend:
\begin{equation}
\tilde{\mathbf{v}}_t = \mathbf{v}_t + \beta_t\,\lambda\,(\hat{\mathbf{m}}_t - \mathbf{m}_t),
\label{eq:fusion}
\end{equation}
where $\mathbf{m}_t$ is computed from the current chunk by Eq.~\eqref{eq:trend}, $\lambda$ is the fusion strength, and $\beta_t \in \{0, 1\}$ indicates whether the Steering Branch is active. With $\lambda = 1$ and $\beta_t = 1$, $\tilde{\mathbf{v}}_t = \hat{\mathbf{m}}_t + \boldsymbol{\delta}_t$: the trend comes from the object--robot spatial relationships and the local variation from the VLA. The shift $\hat{\mathbf{m}}_t - \mathbf{m}_t$ corrects only the translation trend, while the step-to-step adjustments of the VLA, its end-effector orientation, and its gripper commands pass through unchanged. If $\tilde{\mathbf{v}}_t$ exceeds the action bounds, it is rescaled uniformly.

\noindent\textbf{Activation.} $\beta_t = 1$ once the instruction has been grounded and every entity with a task role, as well as every fixture and part, has a state estimate; otherwise $\beta_t = 0$ and the VLA's action is executed unchanged. DuoFrame reverts to the VLA when required spatial states are missing.
\section{Experiments}

\subsection{Experimental Setup}

\paragraph{Simulation Setup} We evaluate DuoFrame on two benchmarks that target spatial shifts at complementary scales, both on LIBERO-Long~\citep{liu2023libero}, the most challenging LIBERO suite of 10 long-horizon tasks with a Franka Panda in robosuite. \textbf{(1) Our Spatial Shifts Benchmark on LIBERO-Long} (Fig.~\ref{fig:bench}) systematically studies \emph{altered and missing spatial cues} at magnitudes and types beyond widely used benchmarks. Shifts form three categories of two families each, and every family is graded into easy, medium, and hard levels by a single physical quantity. \emph{Static Viewpoint} probes how far a policy can depart from its training view. \emph{Rot} rotates the camera about the workspace by an azimuth in $[15^\circ, 30^\circ]$, $[45^\circ, 75^\circ]$, or $[90^\circ, 135^\circ]$, and \emph{Elev} raises or lowers it by one third, two thirds, or all of the admissible range. \emph{Dynamic Viewpoint} probes whether spatial grounding holds when the view changes during execution. \emph{Jump} starts from a rotated view and switches to one on the opposite side, and \emph{Move} keeps the camera in continuous motion at $5$, $10$, or $20^\circ$/s. \emph{Occlusion} probes whether a policy can act on entities whose spatial cues are missing. A black vertical band covering $30\%$, $50\%$, or $70\%$ of the image width hides an object to be moved (\emph{Object}) or the placement target (\emph{Dest}). Shifts that arise within an episode are timed to the stage that depends on them. The band over the object appears right after the first policy query, while \emph{Jump} and \emph{Dest} are triggered at the first grasp, when the motion toward the placement target begins. With 20 trials per task in each of the 18 settings and in the unperturbed suite, every method is evaluated on 3{,}800 episodes that share initial states and perturbation parameters. Sampling ranges and injection rules are given in the supplementary material. \textbf{(2) LIBERO-Plus Camera}~\citep{LIBEROPlus} studies \emph{moderate viewpoint shifts under a public protocol}. We take its 419 camera-viewpoint instances of the LIBERO-Long tasks, where every instance fixes a view that differs from the training view in distance, azimuth, azimuth with elevation, or orientation. It verifies that the gains are not tied to the shifts of the first benchmark.

\begin{table*}[t!]
\centering
\caption{\textbf{Success rates (\%) on the Spatial Shifts Benchmark on LIBERO-Long.} Each perturbation-family column pools three difficulty levels across ten tasks at 20 trials per task and level (600 trials). \textit{Clean} reports the unperturbed tasks under the same protocol (200 trials). \textit{All} includes \textit{Clean} (3800 trials total), while \textit{Pert.} pools only the 18 perturbed cells (3600 trials). Subscripts are 95\% Wilson confidence half-widths.}
\label{tab:bench_main}
\resizebox{\linewidth}{!}{%
\begin{tabular}{c l c c cc cc cc cc}
\toprule
& \multirow{2}{*}{\textbf{Method}} & \multirow{2}{*}{\textbf{Year}} & \multirow{2}{*}{\textbf{Clean}} & \multicolumn{2}{c}{\textbf{Static Viewpoint}} & \multicolumn{2}{c}{\textbf{Dynamic Viewpoint}} & \multicolumn{2}{c}{\textbf{Occlusion}} & \multicolumn{2}{c}{\textbf{Average}} \\
\cmidrule(lr){5-6} \cmidrule(lr){7-8} \cmidrule(lr){9-10} \cmidrule(lr){11-12}
& & & & \textbf{Rot.} & \textbf{Elev.} & \textbf{Jump} & \textbf{Move} & \textbf{Object} & \textbf{Dest.} & \textbf{All} & \textbf{Pert.} \\
\midrule
\multirow{5}{*}{\rotatebox[origin=c]{90}{\textit{Found.}}}
& OpenVLA-OFT~\citep{OpenVLAOFT} & 2025 & $93.00_{\pm3.6}$ & $31.83_{\pm3.7}$ & $62.33_{\pm3.9}$ & $38.50_{\pm3.9}$ & $62.00_{\pm3.9}$ & $40.00_{\pm3.9}$ & $26.67_{\pm3.5}$ & $46.16_{\pm1.6}$ & $43.56_{\pm1.6}$ \\
& $\pi_0$~\citep{pi0} & 2025 & $81.50_{\pm5.4}$ & $42.50_{\pm3.9}$ & $58.83_{\pm3.9}$ & $41.83_{\pm3.9}$ & $60.83_{\pm3.9}$ & $33.33_{\pm3.8}$ & $41.50_{\pm3.9}$ & $48.32_{\pm1.6}$ & $46.47_{\pm1.6}$ \\
& $\pi_{0.5}$~\citep{pi05} & 2025 & $93.00_{\pm3.6}$ & $41.17_{\pm3.9}$ & $65.67_{\pm3.8}$ & $42.33_{\pm3.9}$ & $70.50_{\pm3.6}$ & $51.50_{\pm4.0}$ & $51.67_{\pm4.0}$ & $55.87_{\pm1.6}$ & $53.81_{\pm1.6}$ \\
& X-VLA~\citep{zheng2026x} & 2026 & $92.50_{\pm3.7}$ & $21.17_{\pm3.3}$ & $58.33_{\pm3.9}$ & $20.67_{\pm3.2}$ & $51.50_{\pm4.0}$ & $16.83_{\pm3.0}$ & $39.50_{\pm3.9}$ & $37.71_{\pm1.5}$ & $34.67_{\pm1.6}$ \\
& GR00T N1.7~\citep{gr00t} & 2026 & $90.00_{\pm4.2}$ & $36.33_{\pm3.8}$ & $58.17_{\pm3.9}$ & $41.17_{\pm3.9}$ & $61.67_{\pm3.9}$ & $55.50_{\pm4.0}$ & $58.00_{\pm3.9}$ & $53.82_{\pm1.6}$ & $51.81_{\pm1.6}$ \\
\midrule
\multirow{4}{*}{\rotatebox[origin=c]{90}{\textit{Comp.}}}
& Spatial Forcing~\citep{SpatialForcing} & 2026 & $\mathbf{96.50}_{\pm2.7}$ & $26.50_{\pm3.5}$ & $51.33_{\pm4.0}$ & $27.83_{\pm3.6}$ & $55.67_{\pm4.0}$ & $13.00_{\pm2.7}$ & $36.00_{\pm3.8}$ & $38.29_{\pm1.5}$ & $35.06_{\pm1.6}$ \\
& StableVLA~\citep{StableVLA} & 2026 & $93.00_{\pm3.6}$ & $55.00_{\pm4.0}$ & $57.83_{\pm3.9}$ & $51.33_{\pm4.0}$ & $73.50_{\pm3.5}$ & $49.33_{\pm4.0}$ & $63.67_{\pm3.8}$ & $60.26_{\pm1.6}$ & $58.44_{\pm1.6}$ \\
& AnyCamVLA~\citep{AnyCamVLA} & 2026 & $93.00_{\pm3.6}$ & $52.17_{\pm4.0}$ & $\mathbf{81.83}_{\pm3.1}$ & $48.50_{\pm4.0}$ & $74.83_{\pm3.5}$ & $51.17_{\pm4.0}$ & $53.33_{\pm4.0}$ & $62.03_{\pm1.5}$ & $60.31_{\pm1.6}$ \\
& Anchor-Align~\citep{AnchorAlign} & 2026 & $90.50_{\pm4.1}$ & $59.67_{\pm3.9}$ & $68.33_{\pm3.7}$ & $60.33_{\pm3.9}$ & $73.50_{\pm3.5}$ & $50.83_{\pm4.0}$ & $58.50_{\pm3.9}$ & $63.37_{\pm1.5}$ & $61.86_{\pm1.6}$ \\
\midrule
\rowcolor[HTML]{F6FAFE}
& Ours (OpenVLA-OFT~\citep{OpenVLAOFT}) & -- & $\underline{95.50}_{\pm3.0}$ & $66.67_{\pm3.8}$ & $\underline{80.83}_{\pm3.1}$ & $70.17_{\pm3.7}$ & $\underline{89.00}_{\pm2.5}$ & $74.17_{\pm3.5}$ & $76.83_{\pm3.4}$ & \cellcolor[HTML]{DFEAF4}$77.29_{\pm1.3}$ & \cellcolor[HTML]{DFEAF4}$76.28_{\pm1.4}$ \\
\rowcolor[HTML]{F6FAFE}
& Ours ($\pi_{0.5}$~\citep{pi05}) & -- & $95.00_{\pm3.1}$ & $\mathbf{80.67}_{\pm3.2}$ & $79.17_{\pm3.2}$ & $\mathbf{81.67}_{\pm3.1}$ & $\mathbf{90.83}_{\pm2.3}$ & $\mathbf{80.33}_{\pm3.2}$ & $\underline{78.33}_{\pm3.3}$ & \cellcolor[HTML]{DFEAF4}$\mathbf{82.53}_{\pm1.2}$ & \cellcolor[HTML]{DFEAF4}$\mathbf{81.83}_{\pm1.3}$ \\
\rowcolor[HTML]{F6FAFE}
\multirow{-3}{*}{\rotatebox[origin=c]{90}{\textit{Ours}}}
& Ours (GR00T N1.7~\citep{gr00t}) & -- & $90.50_{\pm4.1}$ & $\underline{73.67}_{\pm3.5}$ & $75.83_{\pm3.4}$ & $\underline{73.83}_{\pm3.5}$ & $81.67_{\pm3.1}$ & $\underline{77.67}_{\pm3.3}$ & $\mathbf{83.00}_{\pm3.0}$ & \cellcolor[HTML]{DFEAF4}$\underline{78.29}_{\pm1.3}$ & \cellcolor[HTML]{DFEAF4}$\underline{77.61}_{\pm1.4}$ \\
\bottomrule
\end{tabular}%
}
\end{table*}

\begin{table}[t!]
\centering
\caption{\textbf{Success rate (\%) on the camera perturbations of LIBERO-Plus.} We evaluate the 419 camera-viewpoint instances of the LIBERO-Long tasks. The columns group the instances by the camera parameter that is changed, with 77 in distance (\textit{Dist.}), 117 in azimuth (\textit{Azim.}), 141 in azimuth and elevation (\textit{Az.+El.}), and 84 in orientation (\textit{Orient.}). \textit{All} pools the 419 instances.}
\label{tab:libero_plus}
\setlength{\tabcolsep}{4pt}
\resizebox{\linewidth}{!}{%
\begin{tabular}{c l ccccc}
\toprule
& \textbf{Method} & \textbf{Dist.} & \textbf{Azim.} & \textbf{Az.+El.} & \textbf{Orient.} & \textbf{All} \\
\midrule
\multirow{5}{*}{\rotatebox[origin=c]{90}{\textit{Found.}}}
& OpenVLA-OFT~\citep{OpenVLAOFT} & $63.64$ & $32.48$ & $34.04$ & $73.81$ & $47.02$ \\
& $\pi_0$~\citep{pi0} & $28.57$ & $52.14$ & $36.88$ & $53.57$ & $42.96$ \\
& $\pi_{0.5}$~\citep{pi05} & $63.64$ & $39.32$ & $35.46$ & $80.95$ & $50.84$ \\
& X-VLA~\citep{zheng2026x} & $2.60$ & $15.38$ & $21.99$ & $10.71$ & $14.32$ \\
& GR00T N1.7~\citep{gr00t} & $57.14$ & $45.30$ & $44.68$ & $47.62$ & $47.73$ \\
\midrule
\multirow{4}{*}{\rotatebox[origin=c]{90}{\textit{Comp.}}}
& Spatial Forcing~\citep{SpatialForcing} & $35.06$ & $42.74$ & $34.04$ & $66.67$ & $43.20$ \\
& StableVLA~\citep{StableVLA} & $58.44$ & $67.52$ & $41.13$ & $76.19$ & $58.71$ \\
& AnyCamVLA~\citep{AnyCamVLA} & $89.61$ & $40.17$ & $64.54$ & $\underline{91.67}$ & $67.78$ \\
& Anchor-Align~\citep{AnchorAlign} & $61.04$ & $69.23$ & $50.35$ & $67.86$ & $61.10$ \\
\midrule
\rowcolor[HTML]{F6FAFE}
& Ours (OpenVLA-OFT~\citep{OpenVLAOFT}) & $\underline{94.81}$ & $70.94$ & $82.27$ & $84.52$ & \cellcolor[HTML]{DFEAF4}$81.86$ \\
\rowcolor[HTML]{F6FAFE}
& Ours ($\pi_{0.5}$~\citep{pi05}) & $\mathbf{96.10}$ & $\mathbf{94.87}$ & $\mathbf{88.65}$ & $\mathbf{95.24}$ & \cellcolor[HTML]{DFEAF4}$\mathbf{93.08}$ \\
\rowcolor[HTML]{F6FAFE}
\multirow{-3}{*}{\rotatebox[origin=c]{90}{\textit{Ours}}}
& Ours (GR00T N1.7~\citep{gr00t}) & $75.32$ & $\underline{88.89}$ & $\underline{82.98}$ & $80.95$ & \cellcolor[HTML]{DFEAF4}$\underline{82.82}$ \\
\bottomrule
\end{tabular}%
}
\end{table}

\begin{table}[t]
\centering
\caption{\textbf{Real-robot results on the xArm6.} Success rate over 15 episodes per condition (3 tasks $\times$ 5 object layouts). Both methods are run on the same layouts (paired).}
\label{tab:real}
\resizebox{\linewidth}{!}{%
\begin{tabular}{l ccc c}
\toprule
\multirow{2}{*}{\textbf{Method}} & \multirow{2}{*}{\textbf{Clean}}
& \multicolumn{2}{c}{\textbf{Perturbations}} & \multirow{2}{*}{\textbf{Average}} \\
\cmidrule(lr){3-4}
& & \textbf{Camera Shift} & \textbf{Occlusion} & \\
\midrule
$\pi_{0.5}$~\citep{pi05} & 13/15 & 1/15 & 4/15 & 40.00\% \\
\rowcolor[HTML]{F6FAFE}
$\pi_{0.5}$~\citep{pi05} + Ours & 14/15 & 12/15 & 12/15 & \cellcolor[HTML]{DFEAF4}\textbf{84.44\%} \\
\bottomrule
\end{tabular}%
}
\end{table}

\paragraph{Real-World Setup} We deploy DuoFrame on an xArm6 with a third-person and a wrist RGB-D camera, on three pick-and-place tasks (a tennis ball into a basket, a medicine bottle onto a cake stand, a cookie box onto a plate). We use \(\pi_{0.5}\)~\citep{pi05}, the best-performing foundation VLA overall in our simulation experiments. We fine-tune it on 50 demonstrations per task, then freeze the policy and evaluate it with and without DuoFrame. Besides the unperturbed scene, we apply the two kinds of spatial shift of our simulation benchmark (Fig.~\ref{fig:real_setup}). \emph{Camera shift} moves the camera by hand to a new pose before each paired trial, $10$--$60$\,cm from the training view (an azimuth of $5^\circ$--$40^\circ$ about the workspace), and the new pose is not provided to either method. \emph{Occlusion} hides the object to be moved behind a black vertical band covering $30\%$, $50\%$, or $70\%$ of the image width, from 3\,s into the episode until its end. Each condition has 5 object layouts per task, and both methods share layouts, camera poses, and band widths, giving 45 matched pairs in total. Details are given in the supplementary material.

\subsection{Experimental Results and In-Depth Analysis}

\begin{figure}[!t]
    \centering
    \includegraphics[width=\linewidth]{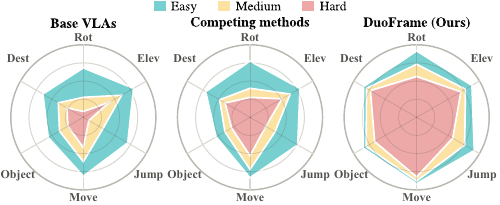}
    \caption{\textbf{Success rate (\%) by perturbation difficulty on LIBERO-Long.} Axes denote perturbation families and colors denote difficulty levels. Each panel averages success rates within a method group.}
    \label{fig:sim_difficulty}
\end{figure}

\paragraph{Simulation Results and Analysis} On our Spatial Shifts Benchmark (Tab.~\ref{tab:bench_main}), the three base VLAs lose about half their clean success rate under perturbation. DuoFrame recovers about two thirds of this loss on each backbone. It raises the success rate under perturbation by 25.80 to 32.72 percentage points across three VLA backbones while maintaining or slightly improving success rates in the unperturbed setting. Even the lowest-scoring DuoFrame variant exceeds the strongest competing method by 14.42 points. The ordering carries over to LIBERO-Plus (Tab.~\ref{tab:libero_plus}), where the lowest DuoFrame result (81.86\%) is above the best competing one (67.78\%). All competing methods still read the motion from the shifted image, through a policy fine-tuned for robustness (StableVLA, Anchor-Align), spatially aligned representations (Spatial Forcing), or a view re-rendered to the training camera (AnyCamVLA), and therefore help only while the image stays interpretable. AnyCamVLA, which is given the true camera pose, performs best on \emph{Elev} and is competitive on the distance and orientation changes of LIBERO-Plus, where the new view shares most of its content with the training view. It falls back to the level of its $\pi_{0.5}$ backbone on both occlusion families and on the azimuth changes of LIBERO-Plus (40.17\% against 39.32\%), which we attribute to content that the shifted view no longer contains. Spatial Forcing attains the best unperturbed success yet drops below its own backbone under perturbation, suggesting that spatial awareness learned at the training view does not transfer either. DuoFrame instead predicts the translation trend from object states in the robot frame, raising success on \emph{Rot} from 41.17\% to 80.67\% for $\pi_{0.5}$. Its lead over competing methods more than doubles from 14.0 percentage points for easy rotations to 28.8 for hard rotations (Fig.~\ref{fig:sim_difficulty}). For both occlusion families, DuoFrame averages higher success on hard trials than competing methods do on easy trials.

\paragraph{Real-Robot Results and Analysis} On the xArm6, the frozen VLA performs similarly with and without DuoFrame in the clean setting, but DuoFrame improves success on all three tasks under both camera shift and occlusion (Tab.~\ref{tab:real}). Across the 30 matched pairs under perturbation, DuoFrame alone succeeds in 20 and the unassisted VLA alone succeeds in one. The Steering Branch trained on clean demonstrations can guide motion in both settings using object positions in the robot base frame, estimated from the shifted view or retained through occlusion.

\subsection{Ablation Studies}

In simulation, we ablate DuoFrame with the $\pi_{0.5}$ backbone on a 700-episode subset of the Spatial Shifts Benchmark, which covers the unperturbed setting and the hard level of each of the six families with 10 trials per task. Each variant changes a single component and is evaluated on the same episodes as the full method. On the real robot, we use the full set of recorded episodes for analysis.

\begin{figure}[t]
\centering
\includegraphics[width=\linewidth]{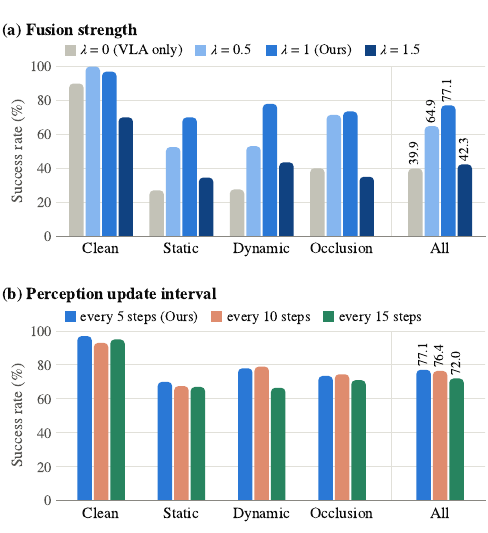}
\caption{\textbf{Ablation on fusion strength and perception update interval.} (a) Fusion strength $\lambda$, where $\lambda = 0$ is the VLA alone. The success rate peaks at $\lambda = 1$. (b) Perception update interval. Success rates remain close to the default when the update interval is doubled or tripled.}
\label{fig:ablation}
\end{figure}

\paragraph{Fusion Strength} The fusion strength $\lambda$ in Eq.~\eqref{eq:fusion} sets how much of the VLA's own trend survives. When steering is active, the executed trend is $(1-\lambda)\,\mathbf{m}_t + \lambda\,\hat{\mathbf{m}}_t$. Fig.~\ref{fig:ablation}(a) shows that $\lambda = 1$ performs best (77.1\%). With $\lambda < 1$, a share $1-\lambda$ of the VLA's trend is retained at each active step. This trend is inferred from images and is what spatial shifts corrupt, so at $\lambda = 0.5$ the loss falls on the viewpoint categories (70.0\% to 52.5\% on Static and 78.0\% to 53.0\% on Dynamic), while Occlusion and the unperturbed tasks, whose viewpoint is unchanged, change little. With $\lambda > 1$, the action extrapolates along the disagreement $\hat{\mathbf{m}}_t - \mathbf{m}_t$. The Steering Branch is trained to regress the demonstrated trend itself, so $\lambda = 1$ already executes it at the demonstrated scale, and $\lambda = 1.5$ degrades even the unperturbed tasks (97\% to 70\%). Full replacement is thus the point where the trend no longer depends on the VLA's reading of the image yet stays within what the Steering Branch has learned.

\paragraph{Perception Update Interval} The Steering Branch refreshes object states every $k$ control steps, and we set $k = 5$ for $\pi_{0.5}$, one update per VLA query. This rate matches the inference speed of the VLA. On the NVIDIA RTX A6000 GPU used in our experiments, one $\pi_{0.5}$ inference takes 0.27\,s, about five steps of the 20\,Hz control loop, and one perception update takes 0.22 to 0.25\,s, so perception keeps pace with the policy. Fig.~\ref{fig:ablation}(b) shows the effect of lengthening the update interval to 10 and 15 steps. The success rate is 76.4\% at $k = 10$, on par with 77.1\% at $k = 5$, and 72.0\% at $k = 15$. The loss at $k = 15$ concentrates on Dynamic Viewpoint (78.0\% to 66.5\%), where the camera moves between updates, and the other categories change by at most 3 points. DuoFrame thus tolerates perception update intervals of two to three times the VLA query interval without a large drop in success rate.

On the real robot, with two NVIDIA RTX 4090 GPUs and a 10\,Hz control loop, one $\pi_{0.5}$ inference takes 0.10\,s and one perception update takes a median of 0.43\,s, so the object states are refreshed every 5 control steps (0.5\,s), more often than the VLA is queried (every 0.8\,s). This 0.5\,s interval matches \(k=10\) in simulation, and perception runs asynchronously on the real robot without blocking the 10\,Hz control loop.

\paragraph{State Memory} The Steering Branch keeps the last estimate of an entity that the current update does not observe. Without this memory, such entities are treated as missing and the success rate drops from 77.1\% to 70.7\%. The drop is largest on Occlusion (73.5\% to 63.0\%), where the Steering Branch stays active in only 57.6\% and 64.4\% of the steps of the two occlusion families, against 97.3\% and 99.0\% with memory. Maintaining object states over time thus keeps steering available when spatial cues are missing.

\begin{figure}[t]
\centering
\includegraphics[width=0.85\linewidth]{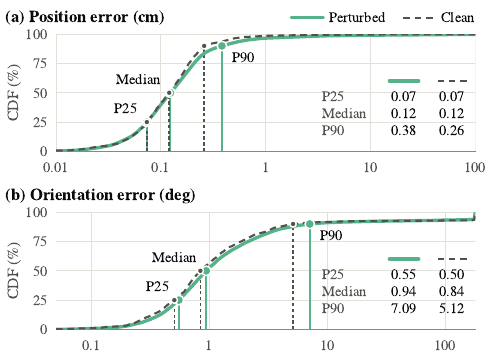}
\caption{\textbf{Error of the estimated object states in simulation.} Cumulative distributions of (a) the position error and (b) the orientation error over all control steps of the $\pi_{0.5}$ run, with the 25th, 50th, and 90th percentiles marked. The curves under perturbation nearly coincide with those on the unperturbed tasks.}
\label{fig:perc_error}
\end{figure}

\paragraph{Perception Reliability} We compare the object states received by the Steering Branch with the simulator ground truth over the 3{,}800 episodes run with $\pi_{0.5}$. Under perturbation, the median and 90th-percentile errors are 0.12 and 0.38\,cm for position, and 0.94$^\circ$ and 7.1$^\circ$ for orientation after accounting for object symmetry (Fig.~\ref{fig:perc_error}). Both distributions nearly coincide with those on the unperturbed tasks. The plateau in Fig.~\ref{fig:perc_error}(b) comes mostly from box-shaped objects estimated in a flipped pose. Tab.~\ref{tab:missing} shows that estimates are available in 98.90\% of perturbed control steps.

On the xArm6, estimate availability across all 6 objects, pooled over control steps, is similar in perturbed and clean runs (96.66\% and 96.70\%, respectively). Across the 30 perturbed episodes, availability reaches 98.09\% for the target and destination. Under both camera shift and occlusion, the 90th-percentile deviation for stationary objects is below 0.8\,cm, and the median horizontal offset at successful grasps is at most 1.0\,cm.

\begin{table}[t]
\centering
\caption{\textbf{Object-state reliability.} Simulation reports percentages for movable objects. \textit{Pending} means awaiting a first estimate, and episode-level \textit{Withdrawn} includes any withdrawal. On the xArm6 (15 episodes per condition), \textit{Rest P90} is the 90th-percentile distance from a stationary object's estimated position to its episode median. \textit{Grasp P50} is the median horizontal distance from the estimated target centre to the gripper at successful grasp closure.}
\label{tab:missing}
\small
\setlength{\tabcolsep}{4pt}
\resizebox{\linewidth}{!}{%
\begin{tabular}{l cccc}
\toprule
\textbf{Simulation} & \multicolumn{3}{c}{\textbf{Control steps}} & \textbf{Objects per episode} \\
\cmidrule(lr){2-4} \cmidrule(lr){5-5}
\textbf{Setting} & \textbf{Estimated} & \textbf{Pending} & \textbf{Withdrawn} & \textbf{Withdrawn} \\
\midrule
Clean & 99.65 & 0.32 & 0.03 & 0.38 \\
Perturbed & 98.90 & 0.82 & 0.28 & 2.03 \\
\midrule
\textbf{xArm6} & \multicolumn{2}{c}{\textbf{Available (\%)}} & \multicolumn{2}{c}{\textbf{Distance (cm)}} \\
\cmidrule(lr){2-3} \cmidrule(lr){4-5}
\textbf{Setting} & \textbf{All six} & \textbf{Target/dest.} & \textbf{Rest P90} & \textbf{Grasp P50} \\
\midrule
Clean & 96.70 & 94.96 & 0.67 & 1.5 \\
Camera shift & 97.35 & 99.09 & 0.54 & 1.0 \\
Occlusion & 95.81 & 96.85 & 0.79 & 0.8 \\
\bottomrule
\end{tabular}%
}
\end{table}

\paragraph{Upper Bound with Ground-Truth States} To measure how much the estimated states cost, Tab.~\ref{tab:oracle} compares DuoFrame with an oracle whose Steering Branch is trained and run on ground-truth object states from the simulator. The oracle reaches 80.4\%, 3.3 points above DuoFrame, and the gap stays within 2.5 points on the unperturbed and viewpoint settings. It widens to 6.0 points only on Occlusion, where states must be held while the entity is hidden. DuoFrame thus remains reliable when it relies on estimated rather than ground-truth states.

\begin{table}[t]
\centering
\caption{\textbf{Estimated versus ground-truth object states.} Success rate (\%) with $\pi_{0.5}$ on the 700-episode subset. The oracle trains and runs the Steering Branch on simulator states.}
\label{tab:oracle}
\small
\setlength{\tabcolsep}{4pt}
\resizebox{\linewidth}{!}{%
\begin{tabular}{l ccccc}
\toprule
\textbf{Object states} & \textbf{Clean} & \textbf{Static} & \textbf{Dynamic} & \textbf{Occlusion} & \textbf{All} \\
\midrule
Ground truth (oracle) & 98.0 & 72.5 & 80.5 & 79.5 & 80.4 \\
Estimated (Ours) & 97.0 & 70.0 & 78.0 & 73.5 & 77.1 \\
\midrule
Difference & $-1.0$ & $-2.5$ & $-2.5$ & $-6.0$ & $-3.3$ \\
\bottomrule
\end{tabular}%
}
\end{table}

\section{Conclusion}
\label{sec:conclusion}

Spatial grounding remains a central challenge for VLA models, which struggle once the spatial cues in their observations are altered or missing. We presented DuoFrame, a dual-branch framework that addresses this challenge by grounding the actions of a frozen VLA in object--robot spatial relationships. Its Steering Branch predicts the translation trend of the upcoming motion from object states maintained in the robot coordinate frame, and a trend-level fusion replaces only this trend in the VLA's actions, leaving local variations, end-effector orientation, and gripper commands to the VLA for manipulation flexibility. Because viewpoint shifts and occlusions do not change the underlying object--robot geometry, DuoFrame restores spatial grounding without retraining the policy or reconstructing its observations. Extensive experiments on multiple simulation benchmarks with various VLA backbones and on the real robot show consistent gains under spatial shifts, including viewpoint changes and occlusions.

\section*{Supplementary Material}
\appendix

\section{Additional Ablation Studies}
\label{sec:supp_ablation}

\subsection{Contribution of the VLA}
\label{sec:supp_abl_local}
\label{sec:supp_abl_vla}

We remove the VLA's local variation $\boldsymbol{\delta}_t$, executing only $\tilde{\mathbf{v}}_t = \hat{\mathbf{m}}_t$ when $\beta_t = 1$. All other settings remain unchanged, with no retraining. We evaluate with $\pi_{0.5}$ on the same 419 LIBERO-Plus Camera instances as the full method. Removing $\boldsymbol{\delta}_t$ lowers success from 93.08\% to 87.11\% (exact McNemar test, $p < 0.001$, Tab.~\ref{tab:supp_abl_vla}). The Steering trend provides most of the gain, while the VLA's local variation adds 5.97 points, supporting their complementary roles and trend-only replacement.

In a separate ablation, we remove the VLA and train $f_\theta$ to predict the full action $(\hat{\mathbf{m}}_t, \hat{\mathbf{r}}_t, \hat{g}_t)$, retaining its inputs, architecture, and training recipe. The robot executes this action when $\beta_t = 1$ and waits otherwise. We use the same 419 paired instances as above. Removing the VLA lowers success from 93.08\% to 72.79\% (exact McNemar test, $p < 0.001$, Tab.~\ref{tab:supp_abl_vla}). The VLA's 20.29-point contribution supports its complementary role.

\begin{table}[t]
\centering
\caption{\textbf{Effect of removing the VLA on LIBERO-Plus Camera.} Success rate (\%) with $\pi_{0.5}$ on the 419 instances. The last row executes the action predicted by the Steering Branch alone.}
\label{tab:supp_abl_vla}
\setlength{\tabcolsep}{4pt}
\resizebox{\linewidth}{!}{%
\begin{tabular}{l c c c}
\toprule
\textbf{Method} & \textbf{Translation} & \textbf{Rotation, gripper} & \textbf{All} \\
\midrule
$\pi_{0.5}$ & $\mathbf{m}_t + \boldsymbol{\delta}_t$ & $\mathbf{r}_t,\ g_t$ & $50.84$ \\
\rowcolor[HTML]{F6FAFE}
Ours ($\pi_{0.5}$) & $\hat{\mathbf{m}}_t + \boldsymbol{\delta}_t$ & $\mathbf{r}_t,\ g_t$ & \cellcolor[HTML]{DFEAF4}$\mathbf{93.08}$ \\
Ours without $\boldsymbol{\delta}_t$ & $\hat{\mathbf{m}}_t$ & $\mathbf{r}_t,\ g_t$ & $87.11$ \\
Ours without the VLA & $\hat{\mathbf{m}}_t$ & $\hat{\mathbf{r}}_t,\ \hat{g}_t$ & $72.79$ \\
\bottomrule
\end{tabular}%
}
\end{table}

\subsection{Object Models Reconstructed from Demonstrations}
\label{sec:supp_abl_models}

We replace scene object models with models reconstructed from demonstrations, as on the real robot, and train $f_\theta$ on the resulting estimated states. Other settings are unchanged. All three backbones are evaluated on the same 700 paired episodes as in the main paper. Success rates differ by at most 2.3 points across backbones (Tab.~\ref{tab:supp_abl_models}), with no significant difference (exact McNemar tests, all $p > 0.05$). DuoFrame works well with object models reconstructed from demonstrations and does not require simulator-provided models.

\begin{table}[t]
\centering
\caption{\textbf{Effect of the object models on the Spatial Shifts Benchmark.} Success rate (\%) on the 700-episode subset of the main paper. The last row uses object models reconstructed from demonstration frames in place of the models of the scene.}
\label{tab:supp_abl_models}
\setlength{\tabcolsep}{4pt}
\resizebox{\linewidth}{!}{%
\begin{tabular}{l c ccc}
\toprule
\textbf{Method} & \textbf{Object models} & $\boldsymbol{\pi}_{\mathbf{0.5}}$ & \textbf{GR00T N1.7} & \textbf{OpenVLA-OFT} \\
\midrule
Frozen VLA & None & $39.9$ & $43.7$ & $31.6$ \\
\rowcolor[HTML]{F6FAFE}
Ours & Scene & $77.1$ & $\mathbf{74.0}$ & $\mathbf{66.0}$ \\
Ours & Reconstructed & $\mathbf{79.0}$ & $72.1$ & $63.7$ \\
\bottomrule
\end{tabular}%
}
\end{table}

\section{Implementation Details of DuoFrame}
\label{sec:supp_implementation}

Settings are shared across simulation backbones unless stated otherwise. Sec.~\ref{sec:supp_real_robot} lists real-robot differences.

\subsection{Object States in the Robot Frame}
\label{sec:supp_states}

Perception uses pretrained models without fine-tuning to estimate $\mathbf{s}^i_t$ in $\{B\}$ (Tab.~\ref{tab:supp_perc_settings}). The Steering Branch can receive these states from other estimators through the same interface. Every $k = 5$ steps, perception receives both cameras' RGB-D images and intrinsics, robot-link poses from forward kinematics, and gripper opening. Forward kinematics gives the wrist-camera pose, while the third-person pose is estimated. Entity models comprise textured object meshes and fixture-part meshes with joint axes, taken from the simulator or reconstructed from real-robot demonstrations. Demonstrations also supply the training camera and fixture poses as initial guesses, without manual calibration or annotation.

\begin{table}[t]
\centering
\caption{\textbf{Settings of the perception module in our experiments.}}
\label{tab:supp_perc_settings}
\fontsize{7.6pt}{9.1pt}\selectfont
\setlength{\tabcolsep}{4pt}
\begin{tabular}{@{}l p{0.66\linewidth}@{}}
\toprule
\textbf{Step} & \textbf{Setting} \\
\midrule
\multicolumn{2}{@{}l}{\textit{Camera localization}} \\
Registration & Trimmed point-to-plane ICP, 30 iterations, closest 90\% of the points kept \\
Global alignment & FPFH features with RANSAC \\
Acceptance & Mean residual $\le 2.5$\,mm and $\le 5\%$ of the arm points more than 1\,cm in front of the observed depth \\
\midrule
\multicolumn{2}{@{}l}{\textit{Object states}} \\
Model frame & Frame of the entity mesh, with the vertical axis of its rest pose \\
Identification & 42 rendered views per model, similarity $\ge 0.3$ \\
Pose & 5 refinement iterations to register, 2 to track \\
Depth check & Agreement within 1.5\,cm, $\ge 50$ agreeing pixels, $\le 20\%$ seen through \\
Withdrawal & $\ge 50\%$ seen through, then a search within 20\,cm \\
Grasp & Opening in $[0.3, 7]$\,cm, change $< 2$\,mm, object within 4\,cm of the fingertips \\
\bottomrule
\end{tabular}
\end{table}

\paragraph{Online camera localization} SAM~3 segments the arm, and point-to-plane ICP registers its masked depth to the arm model posed by forward kinematics. Initialization uses the previous pose, then the training view, then global alignment. Estimates must pass the depth checks in Tab.~\ref{tab:supp_perc_settings}. When the arm is insufficiently visible, registration uses the accumulated static-scene map. This runs at every update, following camera motion without markers or calibration targets.

\paragraph{Objects, fixtures, and parts} SAM~3 generates proposals from generic prompts, DINOv2 (ViT-L/14) identifies them against rendered model views, and FoundationPose estimates depth-verified 6D poses. Registered objects are tracked by refinement, with proposals recomputed only for missing objects. Fixtures are refined from initial guesses. Part joints are fitted to depth, with openness $\kappa^i_t$ normalized from rest. Models supply extents and rotational symmetry for $\psi$, without training object-specific detectors.

\paragraph{State maintenance} States of occluded or out-of-view entities persist indefinitely. A state is withdrawn only when observed depth sees through its stored location, triggering a nearby search. Gripper opening and object proximity detect grasping. Grasped object poses follow the hand by forward kinematics at each control step until release.

\subsection{Task Grounding and Trend Prediction}
\label{sec:supp_trend}

\paragraph{Matching module} The instruction $\ell$ is converted to a skill description $c$ by replacing entity mentions with target, destination, reference, or operated-part roles. Remaining entities receive other. MiniLM embedding similarity matches mentions to category names. Spatial qualifiers distinguish identical candidates using positions in $\{B\}$. Grounding runs once, after the referenced entities are estimated. Until then $\beta_t = 0$. The matching module sends only $c$ and roles to the Steering Branch, allowing other language interfaces.

\begin{table}[t]
\centering
\caption{\textbf{Entries of the entity token $\mathbf{z}^i_t$.} The token has 406 dimensions. The part flag and the missing flag are added to the entries of Eq.~(2) of the main paper.}
\label{tab:supp_token}
\small
\setlength{\tabcolsep}{4pt}
\begin{tabular}{@{}l c p{0.54\linewidth}@{}}
\toprule
\textbf{Entry} & \textbf{Dim.} & \textbf{Content} \\
\midrule
$\phi(\rho^i, n^i)$ & 384 & Embedding of the role followed by the category name \\
$\Delta\mathbf{p}^i_t$ & 3 & Position relative to the end effector, in meters \\
$\|\Delta\mathbf{p}^i_t\|$ & 1 & Distance to the end effector \\
$\Delta\mathbf{p}^i_t / \|\Delta\mathbf{p}^i_t\|$ & 3 & Direction from the end effector \\
$\psi(\mathbf{R}^i_t)$ & 12 & Vertical axis (3), heading (2), extents (3), box-center offset (3), symmetry class (1) \\
Part flag & 1 & One for an articulated part \\
$\kappa^i_t$ & 1 & Openness, zero for objects and fixtures \\
Missing flag & 1 & One when the entity has no state \\
\bottomrule
\end{tabular}
\end{table}

\paragraph{Entity tokens and robot state} Tab.~\ref{tab:supp_token} defines the 406-dimensional token. The all-MiniLM-L6-v2 encoder embeds the role and category name as free text, with mean pooling and unit normalization. The 12-dimensional orientation code includes the vertical axis in $\{B\}$, heading $(\cos \sigma^i\alpha^i_t,\sin \sigma^i\alpha^i_t)$, extents, box-center offset rotated into $\{B\}$, and symmetry class. Here $\alpha^i_t$ is yaw and $\sigma^i\in\{1,2,4\}$ is symmetry order. Axially symmetric entities have zero heading. Missing entities retain only their text embedding and part flag, with other entries zero and the missing flag set. An unseen entity uses the name of the training category with the closest bounding-box and top-surface descriptor, while retaining its own geometry in $\psi$.

$\mathbf{q}_t$ contains 20 steps of gripper opening and its rate of change, plus current axis-angle end-effector orientation and opening. End-effector position enters through $\Delta\mathbf{p}^i_t$.

\paragraph{Network} Separate linear layers project entity tokens and the skill class token $\phi(c)$ to 256 dimensions. A 4-layer Transformer uses 8 heads, feed-forward width 1024, no dropout, and no positional encoding. A 256-unit GRU encodes gripper history. The class token, GRU state, and four current robot-state entries form a 516-dimensional condition. The flow-matching MLP has three 256-unit ReLU layers. Its inputs include this condition, $\mathbf{y}^{\tau}_t$, and a 32-dimensional sinusoidal time embedding. The model has about 4.0\,M parameters. Every control step, $N_s=16$ samples are integrated from $\tau=0$ to 1 with 10 Euler steps and averaged. Noise vectors are drawn once and reused.

\begin{table}[t]
\centering
\caption{\textbf{Training settings of $f_\theta$.} One model is trained for each value of $H$ with otherwise identical settings.}
\label{tab:supp_train}
\small
\setlength{\tabcolsep}{6pt}
\begin{tabular}{@{}l l@{}}
\toprule
\textbf{Setting} & \textbf{Value} \\
\midrule
Demonstrations & 2{,}000 (40 tasks $\times$ 50) \\
Training samples & 112{,}355 \\
Target & Eq.~(3) of the main paper \\
Trend horizon $H$ & 5 or 8 \\
Optimizer & AdamW \\
Learning rate & $10^{-3}$, cosine decay \\
Warmup & 1 epoch, linear \\
Weight decay & $10^{-4}$ \\
Batch size & 256 \\
Epochs & 80 \\
Gradient clipping & 1.0 \\
Missing-state aug. & $p = 0.5$ per sample \\
\bottomrule
\end{tabular}
\end{table}

\paragraph{Training} We replay clean demonstrations through perception and matching at the evaluation interval $k$, selecting every third grounded frame (Tab.~\ref{tab:supp_train}). Targets follow Eq.~(3) of the main paper, in normalized action units and standardized per dimension. No VLA query or perturbed observation is used. Each model covers all tasks. We train one with $H=5$ and another with $H=8$ shared by the two corresponding backbones. Only missing-state augmentation is used, marking a random non-empty subset of objects with role other as missing with probability 0.5 per sample.

\subsection{Manipulation Branch and Trend-Level Action Fusion}
\label{sec:supp_fusion}

\paragraph{Backbones and action interface} Backbone checkpoints, processing, $K$, and $H$ are unchanged (Tab.~\ref{tab:supp_methods}). Chunks are read after backbone de-normalization. The 20\,Hz simulation controller takes $(\mathbf{v}_j,\mathbf{r}_j,g_j)$, with translation and axis-angle increments in $[-1,1]$, where one unit is 5\,cm or 0.5\,rad per step. Trend targets use these same units. Other action spaces are converted to end-effector translation, as on the real robot (Sec.~\ref{sec:supp_real_hardware}). Rotation and gripper commands mainly depend on local geometry from wrist images and proprioception, unaffected by third-person shifts.

\paragraph{Execution and activation} Each query supplies $H$ executed actions. The translation trend $\mathbf{m}_t$ and the local variation $\boldsymbol{\delta}_t$ follow Eq.~(5) of the main paper. The Steering Branch predicts $\hat{\mathbf{m}}_t$ from current states and end-effector pose at every step. Fusion follows Eq.~(6) of the main paper with $\lambda=1$ and preserves $\mathbf{r}_t$ and $g_t$. We enforce only controller bounds by dividing translation by $\max(1,\|\tilde{\mathbf{v}}_t\|_\infty)$, preserving direction. Withdrawing a required state sets $\beta_t=0$ until re-registration.

\section{Simulation Benchmarks and Evaluation Protocols}
\label{sec:supp_benchmarks}

Both benchmarks use the 10 LIBERO-Long tasks, with identical episodes across methods.

\subsection{Spatial Shifts Benchmark on LIBERO-Long}
\label{sec:supp_bench_ours}

\begin{figure*}[t]
\centering
\includegraphics[width=\linewidth]{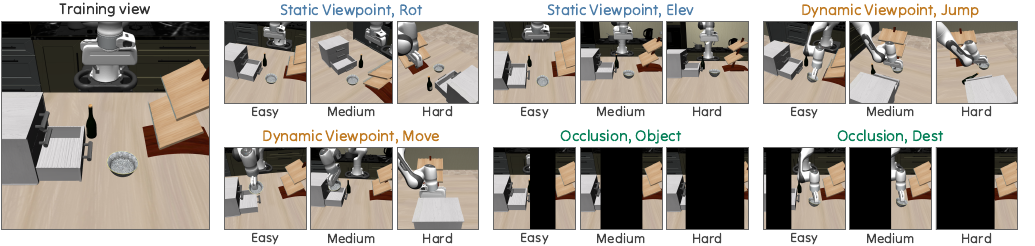}
\caption{\textbf{Input views of the 18 perturbed settings.} Third-person images received by the policy for task T4 from one initial state, next to the training view. \textit{Rot} and \textit{Elev} are shown at the first policy step, \textit{Object} shortly after the first query, \textit{Jump} and \textit{Dest} shortly after their injection at the first grasp, and \textit{Move} after 7.5\,s of camera motion.}
\label{fig:supp_gallery}
\end{figure*}

\paragraph{Evaluation protocol} Only the third-person camera pose or image is perturbed. Wrist observations, tasks, objects, initial states, and physics remain unchanged. Each family varies one physical quantity. A shared manifest fixes each episode's task, initial state, family, level, seed, and parameters. Six families at three levels plus the unperturbed setting use the first 20 official initial states of each task, yielding 200 episodes per setting and 3{,}800 per method (Tab.~\ref{tab:supp_families} and Fig.~\ref{fig:supp_gallery}). Perturbation seeds depend only on setting and initial-state index. Episodes end at success or 520 steps.

\begin{table*}[t]
\centering
\caption{\textbf{Perturbation families of the Spatial Shifts Benchmark.} Every family is graded by one physical quantity. \textit{Onset} is the moment from which the perturbation is in effect.}
\label{tab:supp_families}
\small
\setlength{\tabcolsep}{5pt}
\resizebox{\ifdim\width>\linewidth\linewidth\else\width\fi}{!}{%
\begin{tabular}{@{}l l l c c c l@{}}
\toprule
\textbf{Category} & \textbf{Family} & \textbf{Graded quantity} & \textbf{Easy} & \textbf{Medium} & \textbf{Hard} & \textbf{Onset} \\
\midrule
\multirow{2}{*}{Static Viewpoint} & \textit{Rot} & Azimuth about the workspace & $[15^\circ, 30^\circ]$ & $[45^\circ, 75^\circ]$ & $[90^\circ, 135^\circ]$ & Start of the episode \\
& \textit{Elev} & Share of the admissible elevation range & $1/3$ & $2/3$ & $1$ & Start of the episode \\
\midrule
\multirow{2}{*}{Dynamic Viewpoint} & \textit{Jump} & Azimuth of the views before and after the switch & $[15^\circ, 30^\circ]$ & $[45^\circ, 75^\circ]$ & $[90^\circ, 135^\circ]$ & Start of the episode, switch at first grasp \\
& \textit{Move} & Angular speed of the camera & $5^\circ$/s & $10^\circ$/s & $20^\circ$/s & Start of the episode \\
\midrule
\multirow{2}{*}{Occlusion} & \textit{Object} & Width of the band over the image width & $30\%$ & $50\%$ & $70\%$ & Control step 5 \\
& \textit{Dest} & Width of the band over the image width & $30\%$ & $50\%$ & $70\%$ & First grasp \\
\bottomrule
\end{tabular}%
}
\end{table*}

\paragraph{Viewpoint shifts} Viewpoint shifts move the third-person camera about the workspace pivot $(0,0,0.8)$\,m, preserving its orientation relative to the pivot direction without roll. \textit{Rot} samples azimuth uniformly within the level's range and chooses left or right randomly, preserving height and distance. \textit{Elev} chooses upward or downward randomly and applies the level's fraction of the admissible range, preserving azimuth and distance. The upper limit is directly above the pivot for kitchen/study and $45^\circ$ elevation for living-room scenes. The lower limit is 15\,cm above the tallest task object. Poses remain fixed throughout the episode.

\textit{Jump} switches between views sampled on opposite sides of the training view from the corresponding \textit{Rot} range. \textit{Move} starts at the training view and follows the sphere around the pivot at the specified speed, with slowly drifting random direction. Elevation stays within $[\max(5^\circ,e_0-10^\circ),80^\circ]$, where $e_0$ is the training elevation. Motion turns toward the training view beyond $90^\circ$ deviation.

\paragraph{Occlusion} A full-height black band covers an object to move (\textit{Object}) or a placement entity (\textit{Dest}), chosen randomly if two exist. At injection, its position is sampled uniformly among placements covering the target's projected 3D bounding box. If the target exceeds the band width, the band lies inside its extent. The fixed band masks third-person RGB-D, leaving wrist observations unchanged.

\paragraph{Timing of injection} First grasp requires both fingers to contact a task object. If no grasp occurs by 1.5 times the demonstrations' median first-grasp step, injection occurs then. \textit{Object} begins after the first policy query, while \textit{Jump} and \textit{Dest} affect transport and placement.

\subsection{LIBERO-Plus Camera}
\label{sec:supp_bench_lp}

We evaluate all methods once on the same 419 LIBERO-Long camera-viewpoint instances, using fixed poses, the same success criterion, and a 520-step limit. DuoFrame retains the first benchmark's trend model, perception, and fusion strength.

\section{VLA Backbones and Comparison Methods}
\label{sec:supp_methods}

We use official LIBERO code and released checkpoints, except for fine-tuned GR00T N1.7 (Tab.~\ref{tab:supp_methods}).

\begin{table}[t]
\centering
\caption{\textbf{Policies evaluated in simulation.} \textit{Checkpoint} states whether the weights are a general LIBERO checkpoint or one specific to LIBERO-Long. $K$ is the length of the predicted action chunk and $H$ the number of actions executed before the next query.}
\label{tab:supp_methods}
\fontsize{7.6pt}{9.1pt}\selectfont 
\setlength{\tabcolsep}{9pt}
\resizebox{\ifdim\width>\linewidth\linewidth\else\width\fi}{!}{%
\begin{tabular}{@{}l l l c c@{}}
\toprule
\textbf{Method} & \textbf{Built on} & \textbf{Checkpoint} & $K$ & $H$ \\
\midrule
OpenVLA-OFT & OpenVLA & LIBERO & 8 & 8 \\
$\pi_0$ & & LIBERO & 50 & 5 \\
$\pi_{0.5}$ & & LIBERO & 10 & 5 \\
X-VLA & & LIBERO & 30 & 30 \\
GR00T N1.7 & & LIBERO & 16 & 8 \\
\midrule
Spatial Forcing & OpenVLA-OFT & LIBERO-Long & 8 & 8 \\
StableVLA & VLA-Adapter & LIBERO-Long & 8 & 8 \\
AnyCamVLA & $\pi_{0.5}$ & LIBERO & 10 & 5 \\
Anchor-Align & VLA-Adapter & LIBERO-Long & 8 & 8 \\
\midrule
\rowcolor[HTML]{F6FAFE}
Ours & Each backbone & Unchanged & \multicolumn{2}{c}{Same} \\
\bottomrule
\end{tabular}%
}
\end{table}

\paragraph{Foundation VLAs} $\pi_0$ and $\pi_{0.5}$ use openpi checkpoints. OpenVLA-OFT uses its four-suite checkpoint with two images, proprioception, and a regression head. X-VLA uses 10 flow-matching steps and absolute end-effector poses. GR00T N1.7 is fine-tuned on all four suites for 80k steps with its official recipe.

\paragraph{Comparison methods} Spatial Forcing, StableVLA, and Anchor-Align use released LIBERO-Long checkpoints and evaluation settings. The latter two build on VLA-Adapter~\citep{wang2026vla}. AnyCamVLA uses our $\pi_{0.5}$ checkpoint and its released model to synthesize the training view from both current images before each query. It alone receives ground-truth camera poses, together with intrinsics for synthesis.

\section{Real-Robot Experimental Details}
\label{sec:supp_real_robot}

\subsection{Hardware and Control}
\label{sec:supp_real_hardware}

We use a UFACTORY xArm6 with a parallel gripper and two Intel RealSense D435i cameras, one about 1\,m from the workspace centre and one on the wrist. Both provide $480\times480$ RGB-D crops at 10\,Hz. The VLA receives RGB and joint states, and Steering also uses depth. Two NVIDIA RTX 4090 GPUs run policy inference and perception.

The VLA predicts $K=10$ joint-position targets and gripper commands, executing $H=8$. The next query starts two steps before the current $H$-step execution window ends. Forward kinematics converts targets to end-effector poses and consecutive translation increments. Damped least-squares inverse kinematics, seeded by the VLA target, recovers joint targets, preserving VLA orientation and gripper commands.

Perception starts asynchronously every 5 control steps and applies results when ready. Grasped objects follow the hand between updates.

\subsection{Demonstrations and Training}
\label{sec:supp_real_training}

We collect 50 demonstrations per task at 10\,Hz, varying object/destination positions with all six entities present. $\pi_{0.5}$ is fully fine-tuned for 16k steps on one NVIDIA H200, then frozen. We use AdamW with batch size 128, 1{,}600-step warmup to $5\times10^{-5}$ followed by constant learning rate, gradient clipping 1.0, and EMA decay 0.999.

Steering uses only these 150 clean demonstrations, yielding 14{,}291 perception-derived samples with $H=8$ trend targets. Architecture and training settings match simulation, including 80 epochs.

\begin{table*}[t]
\centering
\caption{\textbf{Success rates (\%) on the Spatial Shifts Benchmark by family and difficulty level.} E, M, and H denote the easy, medium, and hard levels. Every entry covers 200 episodes (10 tasks with 20 trials each), and \textit{Level mean} averages the six families of a level (1{,}200 episodes). The best result of a column is in bold and the second best is underlined.}
\label{tab:supp_levels}
\setlength{\tabcolsep}{3pt}
\resizebox{\linewidth}{!}{%
\begin{tabular}{c l ccc ccc ccc ccc ccc ccc ccc}
\toprule
& \multirow{2}{*}{\textbf{Method}} & \multicolumn{3}{c}{\textbf{Rot.}} & \multicolumn{3}{c}{\textbf{Elev.}} & \multicolumn{3}{c}{\textbf{Jump}} & \multicolumn{3}{c}{\textbf{Move}} & \multicolumn{3}{c}{\textbf{Object}} & \multicolumn{3}{c}{\textbf{Dest.}} & \multicolumn{3}{c}{\textbf{Level mean}} \\
\cmidrule(lr){3-5} \cmidrule(lr){6-8} \cmidrule(lr){9-11} \cmidrule(lr){12-14} \cmidrule(lr){15-17} \cmidrule(lr){18-20} \cmidrule(lr){21-23}
& & E & M & H & E & M & H & E & M & H & E & M & H & E & M & H & E & M & H & E & M & H \\
\midrule
\multirow{5}{*}{\rotatebox[origin=c]{90}{\textit{Found.}}}
& OpenVLA-OFT & $63.0$ & $25.5$ & $7.0$ & $81.5$ & $62.5$ & $43.0$ & $71.0$ & $37.5$ & $7.0$ & $84.5$ & $63.5$ & $38.0$ & $64.5$ & $37.0$ & $18.5$ & $41.5$ & $24.0$ & $14.5$ & $67.7$ & $41.7$ & $21.3$ \\
& $\pi_0$ & $68.5$ & $41.5$ & $17.5$ & $73.5$ & $56.0$ & $47.0$ & $72.5$ & $36.5$ & $16.5$ & $75.5$ & $62.0$ & $45.0$ & $49.5$ & $26.5$ & $24.0$ & $68.5$ & $37.5$ & $18.5$ & $68.0$ & $43.3$ & $28.1$ \\
& $\pi_{0.5}$ & $81.0$ & $39.0$ & $3.5$ & $79.5$ & $69.5$ & $48.0$ & $82.5$ & $40.5$ & $4.0$ & $87.5$ & $70.5$ & $53.5$ & $64.5$ & $56.0$ & $34.0$ & $66.5$ & $48.0$ & $40.5$ & $76.9$ & $53.9$ & $30.6$ \\
& X-VLA & $58.5$ & $5.0$ & $0.0$ & $89.0$ & $61.5$ & $24.5$ & $56.5$ & $5.5$ & $0.0$ & $80.0$ & $52.5$ & $22.0$ & $33.5$ & $16.5$ & $0.5$ & $68.0$ & $34.5$ & $16.0$ & $64.2$ & $29.2$ & $10.5$ \\
& GR00T N1.7 & $69.5$ & $27.0$ & $12.5$ & $76.0$ & $54.5$ & $44.0$ & $71.0$ & $36.0$ & $16.5$ & $78.0$ & $57.0$ & $50.0$ & $67.5$ & $53.5$ & $45.5$ & $77.5$ & $55.5$ & $41.0$ & $73.2$ & $47.2$ & $34.9$ \\
\midrule
\multirow{4}{*}{\rotatebox[origin=c]{90}{\textit{Comp.}}}
& Spatial Forcing & $66.0$ & $12.0$ & $1.5$ & $71.5$ & $50.0$ & $32.5$ & $65.5$ & $15.5$ & $2.5$ & $79.5$ & $63.0$ & $24.5$ & $25.0$ & $9.5$ & $4.5$ & $62.0$ & $23.5$ & $22.5$ & $61.6$ & $28.9$ & $14.7$ \\
& StableVLA & $82.5$ & $51.5$ & $31.0$ & $72.0$ & $56.5$ & $45.0$ & $77.5$ & $46.0$ & $30.5$ & $85.5$ & $72.5$ & $62.5$ & $60.5$ & $50.0$ & $37.5$ & $78.5$ & $64.5$ & $48.0$ & $76.1$ & $56.8$ & $42.4$ \\
& AnyCamVLA & $80.0$ & $38.0$ & $38.5$ & $\mathbf{94.5}$ & $\mathbf{84.0}$ & $67.0$ & $82.0$ & $35.5$ & $28.0$ & $87.0$ & $75.0$ & $62.5$ & $66.5$ & $53.0$ & $34.0$ & $67.5$ & $47.5$ & $45.0$ & $79.6$ & $55.5$ & $45.8$ \\
& Anchor-Align & $81.5$ & $58.5$ & $39.0$ & $80.0$ & $65.5$ & $59.5$ & $79.0$ & $62.5$ & $39.5$ & $81.0$ & $77.0$ & $62.5$ & $64.0$ & $47.0$ & $41.5$ & $74.5$ & $58.0$ & $43.0$ & $76.7$ & $61.4$ & $47.5$ \\
\midrule
\rowcolor[HTML]{F6FAFE}
& Ours (OpenVLA-OFT) & $\underline{90.5}$ & $\underline{68.5}$ & $41.0$ & $\underline{92.5}$ & $\underline{80.0}$ & $\underline{70.0}$ & $\underline{94.5}$ & $\underline{72.5}$ & $43.5$ & $\mathbf{93.5}$ & $\mathbf{92.0}$ & $\underline{81.5}$ & $82.5$ & $\underline{80.0}$ & $60.0$ & $\underline{85.0}$ & $77.5$ & $68.0$ & \cellcolor[HTML]{DFEAF4}$\underline{89.8}$ & \cellcolor[HTML]{DFEAF4}$\underline{78.4}$ & \cellcolor[HTML]{DFEAF4}$60.7$ \\
\rowcolor[HTML]{F6FAFE}
& Ours ($\pi_{0.5}$) & $\mathbf{94.0}$ & $\mathbf{83.0}$ & $\mathbf{65.0}$ & $87.5$ & $77.5$ & $\mathbf{72.5}$ & $\mathbf{95.0}$ & $\mathbf{86.0}$ & $\underline{64.0}$ & $\mathbf{93.5}$ & $\underline{91.5}$ & $\mathbf{87.5}$ & $\mathbf{88.5}$ & $\underline{80.0}$ & $\mathbf{72.5}$ & $82.5$ & $\underline{78.0}$ & $\underline{74.5}$ & \cellcolor[HTML]{DFEAF4}$\mathbf{90.2}$ & \cellcolor[HTML]{DFEAF4}$\mathbf{82.7}$ & \cellcolor[HTML]{DFEAF4}$\mathbf{72.7}$ \\
\rowcolor[HTML]{F6FAFE}
\multirow{-3}{*}{\rotatebox[origin=c]{90}{\textit{Ours}}}
& Ours (GR00T N1.7) & $90.0$ & $68.0$ & $\underline{63.0}$ & $84.0$ & $75.0$ & $68.5$ & $85.5$ & $71.0$ & $\mathbf{65.0}$ & $\underline{88.0}$ & $79.5$ & $77.5$ & $\underline{84.0}$ & $\mathbf{81.0}$ & $\underline{68.0}$ & $\mathbf{86.5}$ & $\mathbf{84.0}$ & $\mathbf{78.5}$ & \cellcolor[HTML]{DFEAF4}$86.3$ & \cellcolor[HTML]{DFEAF4}$76.4$ & \cellcolor[HTML]{DFEAF4}$\underline{70.1}$ \\
\bottomrule
\end{tabular}%
}
\end{table*}

\begin{table*}[t]
\centering
\caption{\textbf{Success rates (\%) on the Spatial Shifts Benchmark by task.} Every entry pools the 18 perturbed settings of a task (360 episodes). Task IDs are defined in Sec.~\ref{sec:supp_sim_tasks}. The best result of a column is in bold and the second best is underlined.}
\label{tab:supp_task_results}
\fontsize{7.6pt}{9.1pt}\selectfont 
\setlength{\tabcolsep}{10.5pt}
\resizebox{\ifdim\width>\linewidth\linewidth\else\width\fi}{!}{%
\begin{tabular}{c l cccccccccc}
\toprule
& \textbf{Method} & \textbf{T1} & \textbf{T2} & \textbf{T3} & \textbf{T4} & \textbf{T5} & \textbf{T6} & \textbf{T7} & \textbf{T8} & \textbf{T9} & \textbf{T10} \\
\midrule
\multirow{5}{*}{\rotatebox[origin=c]{90}{\textit{Found.}}}
& OpenVLA-OFT & $55.8$ & $74.7$ & $48.6$ & $45.8$ & $41.4$ & $33.9$ & $26.4$ & $57.5$ & $15.6$ & $35.8$ \\
& $\pi_0$ & $70.3$ & $64.7$ & $38.3$ & $42.2$ & $47.2$ & $51.4$ & $45.8$ & $65.8$ & $5.6$ & $33.3$ \\
& $\pi_{0.5}$ & $73.6$ & $83.1$ & $41.7$ & $48.3$ & $51.7$ & $68.3$ & $56.1$ & $71.1$ & $13.3$ & $30.8$ \\
& X-VLA & $38.1$ & $38.6$ & $53.6$ & $44.7$ & $31.7$ & $23.6$ & $28.1$ & $32.5$ & $25.0$ & $30.8$ \\
& GR00T N1.7 & $74.7$ & $66.9$ & $65.6$ & $49.4$ & $52.8$ & $63.9$ & $38.9$ & $63.3$ & $11.1$ & $31.4$ \\
\midrule
\multirow{4}{*}{\rotatebox[origin=c]{90}{\textit{Comp.}}}
& Spatial Forcing & $42.8$ & $49.4$ & $36.4$ & $31.4$ & $30.3$ & $67.5$ & $20.3$ & $40.8$ & $9.7$ & $21.9$ \\
& StableVLA & $87.2$ & $76.7$ & $66.9$ & $51.7$ & $75.3$ & $58.1$ & $47.2$ & $75.0$ & $11.4$ & $35.0$ \\
& AnyCamVLA & $84.4$ & $88.3$ & $56.1$ & $49.7$ & $44.7$ & $66.4$ & $\underline{72.8}$ & $83.1$ & $16.7$ & $40.8$ \\
& Anchor-Align & $74.2$ & $85.3$ & $73.3$ & $42.2$ & $74.4$ & $75.3$ & $48.1$ & $76.1$ & $24.2$ & $45.6$ \\
\midrule
\rowcolor[HTML]{F6FAFE}
& Ours (OpenVLA-OFT) & $84.2$ & $\underline{91.4}$ & $83.9$ & $80.3$ & $74.7$ & $\underline{76.1}$ & $60.6$ & $87.5$ & $\mathbf{58.1}$ & $\mathbf{66.1}$ \\
\rowcolor[HTML]{F6FAFE}
& Ours ($\pi_{0.5}$) & $\underline{91.1}$ & $\mathbf{94.7}$ & $\underline{85.0}$ & $\mathbf{91.9}$ & $\mathbf{89.7}$ & $\mathbf{88.6}$ & $\mathbf{78.1}$ & $\mathbf{96.1}$ & $\underline{50.0}$ & $\underline{53.1}$ \\
\rowcolor[HTML]{F6FAFE}
\multirow{-3}{*}{\rotatebox[origin=c]{90}{\textit{Ours}}}
& Ours (GR00T N1.7) & $\mathbf{91.7}$ & $\underline{91.4}$ & $\mathbf{94.7}$ & $\underline{85.8}$ & $\underline{88.3}$ & $\mathbf{88.6}$ & $61.4$ & $\underline{90.6}$ & $42.2$ & $41.4$ \\
\bottomrule
\end{tabular}%
}
\end{table*}

\begin{figure*}[t]
\centering
\includegraphics[width=\linewidth]{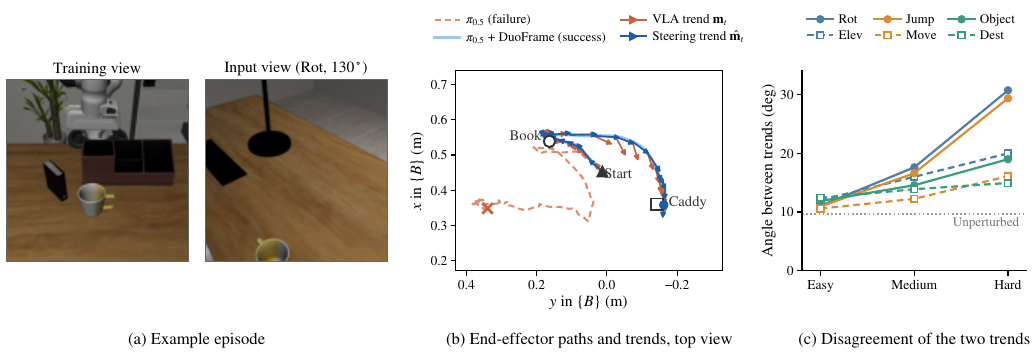}
\caption{\textbf{Translation trends of the two branches.} (a) A hard \textit{Rot} episode with a $130^\circ$ camera rotation. (b) Top view of end-effector paths in $\{B\}$. Arrows show VLA and Steering trends $\mathbf{m}_t$ and $\hat{\mathbf{m}}_t$ along the DuoFrame path, scaled for visibility. (c) Median angle between the trends by family and difficulty for $\pi_{0.5}$ over active Steering steps. The dotted line marks unperturbed tasks.}
\label{fig:supp_trend}
\end{figure*}

\subsection{Perception and Task Grounding}
\label{sec:supp_real_perception}
\label{sec:supp_real_inputs}

Perception follows the simulation pipeline. Encoder-posed arm geometry is registered to depth, with the table plane refining camera height and tilt. After camera movement, localization runs with the arm at rest, without markers, targets, or extra motion. The pose is retained across episodes until the camera moves again.

FoundationPose's model-free setup fits a neural object field to demonstration reference views and extracts a textured mesh. DINOv2 and FoundationPose use it for identification and pose tracking, without CAD models or scans. Sec.~\ref{sec:supp_real_perception_measures} defines the reliability measures.

The simulation matching module grounds targets and destinations once per episode. No task templates, stage annotations, or additional test-time input are required.

\subsection{Perturbations and Evaluation}
\label{sec:supp_real_perturbation}
\label{sec:supp_real_protocol}

Each condition has 5 layouts per task, evaluated in method pairs with identical placements and perturbations. Episodes end at completion or 600 steps (60\,s). Success requires the object to rest in/on its destination. Both methods share workspace and joint-motion limits. Safety stops are failures.

\paragraph{Camera shift} The third-person camera is moved before each paired trial and held fixed for both methods. Displacement spans 10--60\,cm (median 30\,cm), with azimuth $5^\circ$--$40^\circ$ (median $17^\circ$). Neither method receives the new pose.

\paragraph{Occlusion} Identical black bands mask third-person RGB and depth for both methods, fully covering the target's image extent. Widths are $30\%$ for layouts 1--2, $50\%$ for 3--4, and $70\%$ for 5. Bands persist from 3\,s after the first action to episode end. Wrist observations remain unchanged in both perturbations.

\section{Detailed Experimental Results}
\label{sec:supp_results}

\subsection{Simulation Results}
\label{sec:supp_sim_levels}
\label{sec:supp_sim_tasks}
\label{sec:supp_lp_levels}
\label{sec:supp_sim_ablation}

\paragraph{Spatial Shifts Benchmark} DuoFrame improves all three backbones in all 18 perturbed settings (Tab.~\ref{tab:supp_levels}). Gains grow from 13--22 points at easy to 35--42 at hard, where success reaches 60.7--72.7\%, versus at most 47.5\% for other methods. DuoFrame variants lead in 16 settings, with all three exceeding every baseline in those settings. AnyCamVLA leads on easy/medium \textit{Elev}. DuoFrame improves every backbone on all 10 tasks, with a variant leading each (Tab.~\ref{tab:supp_task_results}). Gains span object placement, articulated parts, and two-object sequences. On T9, DuoFrame reaches 42.2--58.1\%, versus at most 25.0\% for other methods.

In Tab.~\ref{tab:supp_task_results}, T1, T2, and T8 denote basket placement of alphabet soup and tomato sauce, cream cheese and butter, and alphabet soup and cream cheese, respectively. The other tasks are stove activation and moka pot placement (T3), bowl placement in the bottom drawer followed by closure (T4), two mugs on the left and right plates (T5), a book in the caddy's back compartment (T6), a mug on a plate and pudding to the plate's right (T7), both moka pots on the stove (T9), and mug placement in the microwave and closure (T10).

\begin{table}[t]
\centering
\caption{\textbf{Success rates (\%) on LIBERO-Plus Camera by difficulty level.} The levels are those assigned by LIBERO-Plus, with 16, 47, 55, 58, and 243 instances. \textit{All} pools the 419 instances.}
\label{tab:supp_lp_levels}
\setlength{\tabcolsep}{4pt}
\resizebox{\linewidth}{!}{%
\begin{tabular}{c l ccccc c}
\toprule
& \textbf{Method} & \textbf{L1} & \textbf{L2} & \textbf{L3} & \textbf{L4} & \textbf{L5} & \textbf{All} \\
\midrule
\multirow{5}{*}{\rotatebox[origin=c]{90}{\textit{Found.}}}
& OpenVLA-OFT & $\mathbf{100.00}$ & $95.74$ & $83.64$ & $55.17$ & $23.87$ & $47.02$ \\
& $\pi_0$ & $\mathbf{100.00}$ & $78.72$ & $70.91$ & $39.66$ & $26.75$ & $42.96$ \\
& $\pi_{0.5}$ & $\underline{93.75}$ & $95.74$ & $83.64$ & $72.41$ & $26.75$ & $50.84$ \\
& X-VLA & $31.25$ & $21.28$ & $21.82$ & $20.69$ & $8.64$ & $14.32$ \\
& GR00T N1.7 & $\underline{93.75}$ & $87.23$ & $80.00$ & $58.62$ & $27.16$ & $47.73$ \\
\midrule
\multirow{4}{*}{\rotatebox[origin=c]{90}{\textit{Comp.}}}
& Spatial Forcing & $\mathbf{100.00}$ & $95.74$ & $61.82$ & $41.38$ & $25.51$ & $43.20$ \\
& StableVLA & $\mathbf{100.00}$ & $\mathbf{100.00}$ & $87.27$ & $62.07$ & $40.74$ & $58.71$ \\
& AnyCamVLA & $\mathbf{100.00}$ & $\underline{97.87}$ & $85.45$ & $72.41$ & $54.73$ & $67.78$ \\
& Anchor-Align & $75.00$ & $89.36$ & $81.82$ & $72.41$ & $47.33$ & $61.10$ \\
\midrule
\rowcolor[HTML]{F6FAFE}
& Ours (OpenVLA-OFT) & $\mathbf{100.00}$ & $91.49$ & $\underline{94.55}$ & $\underline{86.21}$ & $74.90$ & \cellcolor[HTML]{DFEAF4}$81.86$ \\
\rowcolor[HTML]{F6FAFE}
& Ours ($\pi_{0.5}$) & $\mathbf{100.00}$ & $\mathbf{100.00}$ & $\mathbf{98.18}$ & $\mathbf{93.10}$ & $\mathbf{90.12}$ & \cellcolor[HTML]{DFEAF4}$\mathbf{93.08}$ \\
\rowcolor[HTML]{F6FAFE}
\multirow{-3}{*}{\rotatebox[origin=c]{90}{\textit{Ours}}}
& Ours (GR00T N1.7) & $\mathbf{100.00}$ & $95.74$ & $\underline{94.55}$ & $77.59$ & $\underline{77.78}$ & \cellcolor[HTML]{DFEAF4}$\underline{82.82}$ \\
\bottomrule
\end{tabular}%
}
\end{table}

\paragraph{LIBERO-Plus Camera} All DuoFrame variants outperform the competing methods from level 3 onward. The gap is widest at level 5, where DuoFrame reaches 74.90--90.12\%, versus 8.64--27.16\% for base VLAs and 25.51--54.73\% for competitors (Tab.~\ref{tab:supp_lp_levels}). DuoFrame with $\pi_{0.5}$ exceeds 90\% at every level.

\begin{table}[t]
\centering
\caption{\textbf{Ablation results by setting.} Success rate (\%) with $\pi_{0.5}$ on the 700-episode subset of the main paper. Every perturbed column is the hard level of one family, and every column has 100 episodes. \textit{All} pools the 700 episodes.}
\label{tab:supp_abl_cells}
\setlength{\tabcolsep}{4pt}
\resizebox{\linewidth}{!}{%
\begin{tabular}{l ccccccc c}
\toprule
\textbf{Variant} & \textbf{Clean} & \textbf{Rot.} & \textbf{Elev.} & \textbf{Jump} & \textbf{Move} & \textbf{Object} & \textbf{Dest.} & \textbf{All} \\
\midrule
$\pi_{0.5}$ ($\lambda = 0$) & $90.0$ & $3.0$ & $51.0$ & $3.0$ & $52.0$ & $35.0$ & $45.0$ & $39.9$ \\
\rowcolor[HTML]{F6FAFE}
Ours ($\lambda = 1$, $k = 5$) & $97.0$ & $68.0$ & $72.0$ & $65.0$ & $91.0$ & $75.0$ & $72.0$ & \cellcolor[HTML]{DFEAF4}$77.1$ \\
\midrule
$\lambda = 0.5$ & $100.0$ & $29.0$ & $76.0$ & $34.0$ & $72.0$ & $73.0$ & $70.0$ & $64.9$ \\
$\lambda = 1.5$ & $70.0$ & $37.0$ & $32.0$ & $36.0$ & $51.0$ & $35.0$ & $35.0$ & $42.3$ \\
\midrule
$k = 10$ & $93.0$ & $58.0$ & $77.0$ & $65.0$ & $93.0$ & $77.0$ & $72.0$ & $76.4$ \\
$k = 15$ & $95.0$ & $60.0$ & $74.0$ & $64.0$ & $69.0$ & $69.0$ & $73.0$ & $72.0$ \\
\midrule
Without state memory & $95.0$ & $58.0$ & $67.0$ & $56.0$ & $93.0$ & $63.0$ & $63.0$ & $70.7$ \\
Ground-truth states & $98.0$ & $73.0$ & $72.0$ & $73.0$ & $88.0$ & $81.0$ & $78.0$ & $80.4$ \\
\bottomrule
\end{tabular}%
}
\end{table}

\begin{table}[t]
\centering
\caption{\textbf{Share of control steps with the Steering Branch active (\%).} Same episodes and columns as Tab.~\ref{tab:supp_abl_cells}. \textit{All} pools the control steps of all episodes.}
\label{tab:supp_abl_active}
\setlength{\tabcolsep}{4pt}
\resizebox{\linewidth}{!}{%
\begin{tabular}{l ccccccc c}
\toprule
\textbf{Variant} & \textbf{Clean} & \textbf{Rot.} & \textbf{Elev.} & \textbf{Jump} & \textbf{Move} & \textbf{Object} & \textbf{Dest.} & \textbf{All} \\
\midrule
\rowcolor[HTML]{F6FAFE}
Ours & $99.9$ & $97.6$ & $98.1$ & $97.5$ & $99.5$ & $97.3$ & $99.0$ & \cellcolor[HTML]{DFEAF4}$98.4$ \\
Without state memory & $92.9$ & $88.0$ & $89.8$ & $85.6$ & $89.3$ & $57.6$ & $64.4$ & $80.4$ \\
\bottomrule
\end{tabular}%
}
\end{table}

\paragraph{Ablation studies} Tabs.~\ref{tab:supp_abl_cells} and~\ref{tab:supp_abl_active} detail success rates and Steering activation by setting.


\subsection{Real-Robot Results}
\label{sec:supp_real_results}

\begin{table}[t]
\centering
\caption{\textbf{Real-robot success by task.} Successful trials out of 5 object layouts per task and condition on the xArm6.}
\label{tab:supp_real_task}
\small
\setlength{\tabcolsep}{4pt}
\resizebox{\linewidth}{!}{%
\begin{tabular}{l l ccc c}
\toprule
\textbf{Condition} & \textbf{Method} & \textbf{Ball} & \textbf{Bottle} & \textbf{Cookie box} & \textbf{All} \\
\midrule
\multirow{2}{*}{Clean} & $\pi_{0.5}$ & 3/5 & 5/5 & 5/5 & 13/15 \\
& \cellcolor[HTML]{F6FAFE}$\pi_{0.5}$ + Ours & \cellcolor[HTML]{F6FAFE}4/5 & \cellcolor[HTML]{F6FAFE}5/5 & \cellcolor[HTML]{F6FAFE}5/5 & \cellcolor[HTML]{DFEAF4}\textbf{14/15} \\
\midrule
\multirow{2}{*}{Camera shift} & $\pi_{0.5}$ & 0/5 & 0/5 & 1/5 & 1/15 \\
& \cellcolor[HTML]{F6FAFE}$\pi_{0.5}$ + Ours & \cellcolor[HTML]{F6FAFE}4/5 & \cellcolor[HTML]{F6FAFE}4/5 & \cellcolor[HTML]{F6FAFE}4/5 & \cellcolor[HTML]{DFEAF4}\textbf{12/15} \\
\midrule
\multirow{2}{*}{Occlusion} & $\pi_{0.5}$ & 2/5 & 0/5 & 2/5 & 4/15 \\
& \cellcolor[HTML]{F6FAFE}$\pi_{0.5}$ + Ours & \cellcolor[HTML]{F6FAFE}5/5 & \cellcolor[HTML]{F6FAFE}2/5 & \cellcolor[HTML]{F6FAFE}5/5 & \cellcolor[HTML]{DFEAF4}\textbf{12/15} \\
\bottomrule
\end{tabular}%
}
\end{table}

Under camera shift, DuoFrame succeeds in 4/5 trials per task, versus 1/15 overall for the base policy (\cref{tab:supp_real_task}). Perturbed pairs yield $p=2\times10^{-5}$ (exact McNemar test). Across all 45 pairs, DuoFrame alone succeeds in 22 and the base policy alone in 2 ($p=4\times10^{-5}$).

\paragraph{Occlusion duration} Visibility requires at least a quarter of the projected model to lie within the unmasked image. At grasp, third-person invisibility lasts a median 4.3\,s (maximum 9.7\,s). Maintained states support success in all four episodes with 2.5--9.5\,s of invisibility in both cameras.

\subsection{Perception Reliability Measures}
\label{sec:supp_sim_perception}
\label{sec:supp_real_perception_measures}

We define the main paper's perception metrics below.

\paragraph{Simulation} We compare estimates with ground truth over all steps of 3{,}800 $\pi_{0.5}$ episodes, totaling about 6.2 million entity states. Position error is geometric-center distance in $\{B\}$. Orientation error is the rotation angle minimized over entity symmetries. Objects sharing a model are interchangeable. States are \textit{Estimated} when held, \textit{Pending} before first estimation, and \textit{Withdrawn} between withdrawal and re-registration. The episode-level measure counts objects withdrawn at least once.

\paragraph{Real robot} Across all 45 DuoFrame episodes, availability is the fraction of steps with estimates, pooled per condition for all six entities or task targets/destinations. Perturbed values pool both perturbations.

\textit{Rest P90} is the 90th percentile of estimated-position distances from each entity's per-episode median, pooled across steps. We include unmoved entities throughout and destinations until grasp. \textit{Grasp P50} is the median horizontal distance from estimated target center to encoder-derived gripper position at commanded closure in successful episodes.

\section{Qualitative Results}
\label{sec:supp_qualitative}


Under a $130^\circ$ camera rotation (Fig.~\ref{fig:supp_trend}(a,b)), the Steering trend points toward the book and then the caddy. The VLA alone moves away from the caddy and fails, while trend-level fusion completes the task.

Across 3{,}800 episodes, median trend disagreement grows with difficulty in every family (Fig.~\ref{fig:supp_trend}(c)), from $9.7^\circ$ unperturbed to $30.7^\circ$ for hard \textit{Rot} and $29.3^\circ$ for hard \textit{Jump}. We measure active steps, excluding near-zero trends. Steering thus increases correction with spatial shift.

\end{document}